\documentclass{article}
\usepackage[T1]{fontenc}
\usepackage{iclr2027_conference,times}
\usepackage{mathptmx}
\usepackage{hyperref}
\usepackage{url}
\usepackage{booktabs}
\usepackage{graphicx}
\usepackage{amsmath}
\usepackage{amssymb}
\usepackage{multirow}
\usepackage{subcaption}
\usepackage{float}
\usepackage{placeins}  %
\usepackage{pifont}  %

\title{Where Cross-Modal Reasoning Distillation Hurts, and How to Undo It}

\iclrfinalcopy
\author{%
  Xin Ren$^{*}$\qquad Jun Huang$^{*}$\qquad Yanlang Zheng$^{\dagger}$\\[2pt]
  Shenzhen Institute for Advanced Study, University of Electronic Science and Technology of China\\[2pt]
  \smash{$^{*}$}\,Equal contribution.\qquad \smash{$^{\dagger}$}\,Corresponding author.%
}
\hypersetup{
  hidelinks,
  pdftitle={Where Cross-Modal Reasoning Distillation Hurts, and How to Undo It},
  pdfauthor={Xin Ren, Jun Huang, Yanlang Zheng}
}

\newcommand{\ci}[2]{{$[#1,\,#2]$}}

\begin{document}
\begingroup
\setlength{\tabcolsep}{0pt}
\maketitle
\endgroup

\begin{abstract}
Distilling the chain-of-thought of a text-only language model into a
vision-language model is a mainstream way to strengthen multimodal reasoning.
Its two known side effects, worse perception and more hallucination, are accepted
as the price of the reasoning gained. This judgment has never been tested:
existing work reports only benchmark totals, which hide whether the gain is real
and where the cost falls, and the tools behind these totals are themselves biased.
We ask three questions: Is the gain real? Where does the cost fall, and why? Can
the cost alone be removed while the reasoning is kept? We first repair two
evaluation tools in wide use: the answer extractor misses concise models' answers,
and the hallucination matcher under-counts hallucination. Repaired, they show no
measurable gain on any of five benchmarks, while the cost is paid in full. The
cost has three parts, each with its own cause and remedy.
(i)~\emph{Unstated answers}: forcing a conclusion at inference recovers them, with
no weight changed. (ii)~\emph{Hallucination}: mostly the cost of length, not of
reasoning; a teacher with shorter traces removes it. (iii)~\emph{Perception cost}:
it falls only on questions that require the image, because a teacher that cannot
see takes away the sight the student already had. Interpolating the distilled
weights back toward the original ones, with no training, recovers most of the lost
accuracy while keeping most of the reasoning habit; we call this
\emph{behavior-preserving interpolation}.
\end{abstract}

\section{Introduction}
\label{sec:intro}

\suppressfloats[t]  %
\begin{figure}[t]
\centering
\includegraphics[trim=0 6.5bp 0 2bp,clip,width=0.9\textwidth]{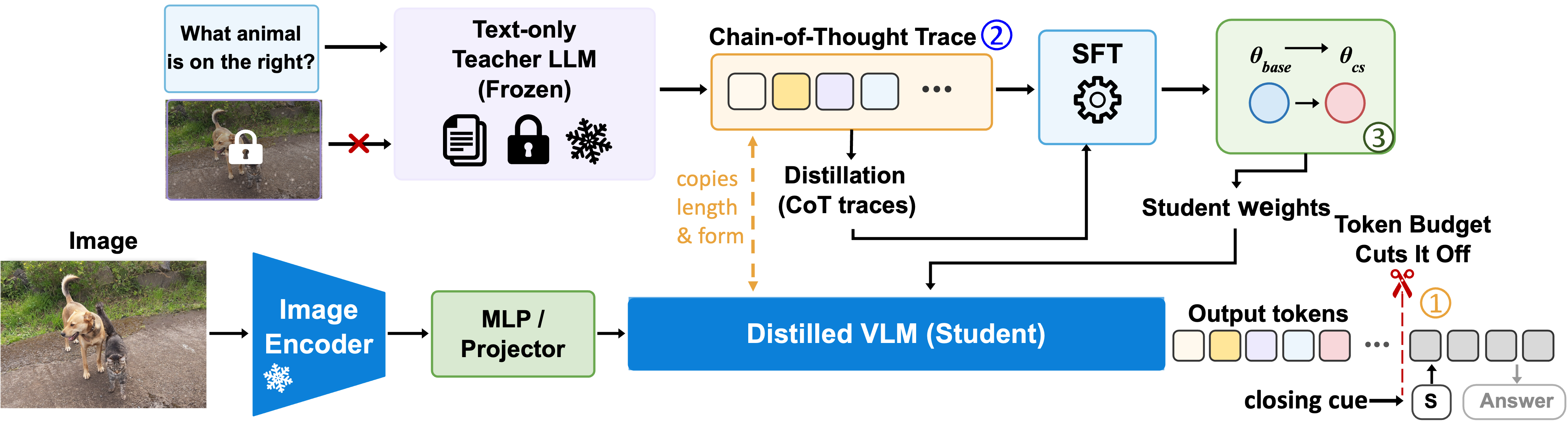}
\caption{The distillation pipeline. \ding{192}--\ding{194}: where the three parts of the cost arise (Figure~\ref{fig:parts}).}
\label{fig:mechanism}
\end{figure}

Distilling the chain-of-thought traces of a text-only language model into a vision-language model is a standard route to multimodal reasoning. It has two known side effects: the student's ability to see degrades, and it hallucinates more. Both have been reported on the 3B, 7B, and 72B Qwen2.5-VL, on Qwen3-VL, on InternVL3, and even on GPT-4o~\citep{vold2025,morethought2025,cotspatial2025,seeingthinking2026,morethinkinglessseeing2025}. The field broadly accepts them as the price of the reasoning ability gained, so every model trained along this route pays it.

This raises a practical question: whether this price is worth paying decides whether this route should be taken at all, and how. Answering it requires three things that existing work does not provide.
\textbf{Is the gain from distillation real?} Existing work reports only benchmark totals, from tools that are unfair to concise models.
\textbf{Where does the cost fall, and what causes it?} A total says how large the cost is, not where or why.
\textbf{Can the cost alone be removed while the learned reasoning is kept?} Existing work accepts the cost as one whole, so it cannot be removed piece by piece.
Around these three questions, this paper studies the gain and cost of cross-modal reasoning distillation systematically: we repair the evaluation tools to measure gain and cost correctly, and give a remedy for each cause.

Take the first question. The two numbers themselves are wrong: the two instruments the field now uses to measure them are both bent. The answer extractor is tuned to the reasoning template and misses a concise model's answers, favoring the model that writes more, and the model that writes more is precisely the distilled one: this alone creates, out of nothing, a 10-point gain for the student on WeMath. The hallucination matcher judges objects by word-vector similarity and mistakes similarity for identity, reporting every model's hallucination about four points too low. The matcher's defect is in AMBER's reference implementation itself.
Once they are repaired, this pricing no longer holds. We reproduced the cold-start stage following the original authors' recipe, and no gain is measured on any of five benchmarks; three of these five are exactly the three on which the original paper reports its largest gains. The field does not deny this point (\S\ref{sec:verdict}), but the real question is where the cost arises, and on that the field has had no definite conclusion.

We use the teacher itself as a probe: questions it answers correctly without the image are text-solvable, the rest image-requiring. On the image-requiring questions the student drops below the base by 12.55 points on MathVista and 7.05 on MMStar, and no loss is measured on the text-solvable ones. A teacher that cannot see took away the sight the student already had. On MathVista the student's median answer is 1,107 words and the base's 3---the student did learn the teacher's habit. What it learned is the form, not the ability. No measurable gain, yet the cost is paid in full.

\textbf{The cost is not one thing but three (Figures~\ref{fig:mechanism} and~\ref{fig:parts}), and so need not be accepted as a whole: each can be removed on its own.} Our contributions are four: one for each of the three, plus repairing the instruments.
\textbf{Answers the student never states.} Before a conclusion is forced, the student drops 19.00 points on MathVista, and half of this closes once it is made to state an answer at the budget: forcing a conclusion at inference recovers $+10.00$ points, without a single weight changed.
\textbf{Hallucination: it is mostly the cost of length, not of reasoning.} The teacher sets how long the student writes: distilled again from a reasoning teacher with shorter traces, the student's 8.26 points of extra hallucination fall to $-0.36$, no longer resolvable from the base.
\textbf{Perception cost: the one neither of the first two can cure.} One scalar that averages the distilled weights back toward the original ones separates it from the reasoning habit, with no training. On a test set of 400 MathVista questions used for no choice, the ratio a fixed rule picks on a separate selection set scores 8.00 points above the student with no resolvable perception cost, and a ratio that keeps 84\% of the reasoning habit scores 5.00 above it, again with none. We call this behavior-preserving interpolation (BPI).
\textbf{Three instruments.} We replaced all three: the extractor by one set of rules for every model, the matcher by exact object matching, and the benchmark average by blind-teacher stratification, with which any comparison asks ``where does the loss fall''.

\section{Setup}
\label{sec:setup}

We rebuilt the two-stage recipe of VOLD~\citep{vold2025} from its description: first fine-tune the vision-language model on the reasoning traces of a text-only teacher (cold start), then run on-policy reinforcement learning together with on-policy distillation from the teacher (the student generates, and the teacher's distribution at each token pulls it toward the teacher). The model being distilled is Qwen2.5-VL-3B-Instruct~\citep{qwen25vl2025}, the teacher is Qwen3-8B~\citep{qwen32025}, and the vision tower is frozen throughout, so every point of perception loss below occurs with the vision encoder unchanged. Below, \emph{base} is the model before distillation and \emph{student} the checkpoint after cold start; every claim about capability concerns only the cold-start step, which was trained only once. This recipe has no public implementation (configuration in Appendix~\ref{app:config}), so we do not pursue matching VOLD's absolute scores: every comparison is between models of one pipeline.
Accuracy is measured on five benchmarks: MathVista~\citep{mathvista} and MMStar~\citep{mmstar} (perception-heavy), plus LogicVista~\citep{logicvista}, WeMath~\citep{wemath}, and MathVision~\citep{mathvision}, each on its first 300 questions, all with a conclusion forced at the budget by Eq.~\eqref{eq:force}, the base included. Hallucination is CHAIR~\citep{chair2018} on all 1,004 AMBER~\citep{amber} images, lower is better (Eq.~\eqref{eq:chair}). Every comparison is item- or image-paired, with a 95\% bootstrap interval; a difference whose interval excludes zero is called resolvable, and otherwise unresolvable---and we never read an unresolvable difference as equality.

\section{None of the Three Instruments Is Neutral}
\label{sec:measurement}

Every comparison in the original paper passes through three instruments, all used in the field as standard, and none of them is neutral. Any work comparing a long-reasoning model with a concise base inherits all three errors at once. The extractor is not bent at random: it creates a gain that does not exist in one place and hides a cost that does in another, both pushing the numbers toward ``the bargain is worth it''. The matcher is bent evenly, reporting every model's hallucination about four points too low. The third gives only a total, like a bill with no itemization: this cost looks as if the model got worse, when only one ability was taken away (\S\ref{sec:capability}).

\subsection{The Answer Extractor}
\label{sec:extractor}

Long-reasoning models end with a template (\verb|\boxed{}|, ``the answer is (B)''); models that answer directly do not. An extractor tuned to the template can read the former but not the latter. This defect appeared four times in our reproduction, and each time it overestimated the side that writes longer.
The fourth time went like this: on WeMath, 105 of the base's responses cannot be read, most often written as ``the correct answer is: D''. The extractor does not recognize these forms, so these 105 are recorded as unanswered and all counted wrong, which puts the base's score at 41.67\%, while its true score is 52.00\%. The student ends with \verb|\boxed{}|, which the extractor recognizes: 52.00\%---not a hair different from the base's true score. The student appears to earn 10 points and in fact earns none. VOLD reports on HallusionBench that the student has no hallucination cost, but scored under the convention it was published with, the gap is in fact $-1.68$, all of it from the student's unreadable responses (Appendix~\ref{app:extractor}). The same extractor defect creates a gain out of nothing in one place and hides a cost in another.
Scored with VOLD's own pipeline (VLMEvalKit with a GPT-4o-mini judge), the conclusion still holds: the student shows no gain on any benchmark (Appendix~\ref{app:vold}). But the original pipeline is biased as well. VLMEvalKit's built-in rule for MMStar recognizes only short direct answers and reads almost none of the student's long-reasoning responses: on the same responses, the base scores 54.33\% and the student 0.33\%. The GPT-4o-mini judge is no different. The items it marks wrong while symmetric extraction marks them right are almost all the student's forced conclusions: the student wrote the right answer, and the judge marked it wrong (MathVista 11 of 11, LogicVista 22 of 22, WeMath 37 of 37). The extractors in common use are all partial: each favors the model whose format it was tuned to, so when they are used to compare a concise model with a long reasoner, the conclusion depends on which extractor was used.

These errors point to one thing: the extraction rules grew out of the output format of one particular model. We designed a set of rules that does not look at which model it is reading, called \textbf{symmetric extraction}; it consists of two principles.
\emph{First, the set of forms is fixed.} The accepted answer forms are listed in advance (Appendix~\ref{app:extractor}), the same set is used for all models, and nothing may be added or removed because of some model's output format.
\emph{Second, the answer must be stated, not merely present.} We take the last answer stated in the response and never match by substring containment---a ``B'' appearing in a piece of reasoning does not mean the answer is B.
These rules carry over directly to any evaluation that compares models of different lengths; with them in place, the base's suppressed score comes back while the student, which writes long reasoning, barely moves---the defect only ever pressed on one side (Appendix~\ref{app:extractor}).

\subsection{The Hallucination Matcher}
\label{sec:amber}

AMBER judges whether an object is a hallucination by whether it is on the image's annotation list. Write $O_r$ for the objects that response $r$ mentions, $G_r$ for the objects annotated in the image, and $A_r$ for the hallucination-prone objects the annotation lists; CHAIR is pooled over all responses:
\begin{equation}
\mathrm{CHAIR} = 100 \cdot \frac{\sum_r \bigl|\{\, o \in O_r : h(o) = 1 \,\}\bigr|}{\sum_r |O_r|}.
\label{eq:chair}
\end{equation}
The two implementations differ only in how $h$ decides. The reference implementation asks about similarity first: as soon as the spaCy word-vector similarity between $o$ and some object in $G_r$ exceeds the threshold (0.8 by default), it sets $h(o) = 0$, before $A_r$ is ever consulted. But similar is not the same: the model says ``dog'', the list has only ``cat'', the two words' similarity is 0.802, and the matcher decides that ``dog is on the list''---so this hallucination does not count.
On the base's 1,004 descriptions, this rule reports 203 fewer hallucinated objects than exact matching---real hallucinations, let through only because they are close to some word on the list (Appendix~\ref{app:matcher}); CHAIR therefore shrinks from 15.38 to 11.13. The CHAIR of six models spans 12.27 to 24.34, while the understatement stays between 3.64 and 4.25. Any AMBER CHAIR reported with the reference implementation can be read directly as about 4 points too low, whichever model is measured.
Exact matching is not our invention: the definition of CHAIR~\citep{chair2018} requires identity, and item-by-item comparison is how it was done in the first place. We only change it back, letting identity decide first: $o$ is a hallucination if it appears verbatim in $A_r$ and faithful if it appears verbatim in $G_r$, and similarity is consulted only when it is on neither list. All our CHAIR values use it.

\subsection{An Average That Measures Size, Not Location}
\label{sec:blindstrat}

The third instrument favors no one; it is only too coarse. A benchmark average is one number computed by mixing ``questions that can be answered only by looking at the image'' with ``questions that can be answered without looking at it'', and the accuracies measured on these two kinds can move in opposite directions. The reported number neither correctly represents the size of the loss nor points to its location.
To answer ``where does it fall'', we first sort the questions by \textbf{blind-teacher stratification}. We let the text-only teacher $T$ itself answer every question $q$ once without the image; the ones it answers wrong count as image-requiring, and the ones it answers correctly as text-solvable: $S_{\mathrm{img}} = \{q : T(q) \neq y_q\}$ and $S_{\mathrm{txt}} = Q \setminus S_{\mathrm{img}}$. The accuracy difference between any two models $A$ and $B$ over a whole benchmark is then exactly a weighted sum over the two strata:
\begin{equation}
\Delta(Q) = \frac{|S_{\mathrm{img}}|}{|Q|}\,\Delta(S_{\mathrm{img}}) + \frac{|S_{\mathrm{txt}}|}{|Q|}\,\Delta(S_{\mathrm{txt}}),
\qquad
\Delta(S) = \frac{100}{|S|} \sum_{q \in S} \bigl(c_A(q) - c_B(q)\bigr),
\label{eq:strata}
\end{equation}
where $c_M(q)$ is whether model $M$ answers $q$ correctly. When the two terms have opposite signs, the average hedges the loss away. MMStar is exactly this case: the student is 3.33 points below the base, which splits as $-3.33 = \frac{241}{300}(-7.05) + \frac{59}{300}(+11.86)$---7.05 points lower on the 241 image-requiring questions, while on the other 59 text-solvable questions its point estimate is instead higher, so a seven-point loss is hedged down to three (MMStar's text-solvable stratum is mostly items the teacher guessed right; Appendix~\ref{app:strata}).
The split need not be perfect, only fixed in advance and the same for all models---a question sorted wrongly is sorted wrongly for both sides. With this split, ``where does the cost of one training intervention fall'' becomes a question that can be answered. The labels come from one greedy pass capped at 1{,}024 tokens, where most answers are cut off, so ``image-requiring'' means ``not answered correctly within that budget''. Relabeling three other ways moves up to a third of the items; the MathVista result holds under all of them (Appendix~\ref{app:strata}).

\textbf{Takeaway. A reported number is not a property of the model; it is the joint product of the model and the instruments that measure it.} And the choice of instrument is not an error term: the amount it moves the number is as large as the effect being measured, and sometimes it is the effect itself. All three instruments are cheap to repair: the first two need only a rerun over responses already generated, and the third only one pass of the teacher over the questions without the image.

\section{What the Cost Is}
\label{sec:capability}

On none of the five benchmarks is the cold-start student resolvably more accurate than the base; the cost is resolvable only on the image-requiring questions, and is concentrated on a set of questions the base gets at a glance---which the student, after reasoning at length, instead answers wrong.

\subsection{No Gain on Five Benchmarks}
\label{sec:verdict}

Table~\ref{tab:verdict} compares base and student on the same questions and extractor, with forced conclusions (Eq.~\eqref{eq:force}). Of the five benchmarks, three show no resolvable difference, and the other two show a loss: 9.67 points on MathVista and 7.33 on LogicVista. On MathVista, without forcing, 36 of the student's responses yield no answer, and the loss is 19.00 (\S\ref{sec:truncation}). And three of these five---MathVision, LogicVista, and WeMath---are exactly the three that the recipe reports as rising most after its whole pipeline has run.

\begin{table}[t]
\centering
\caption{Base, student, $\lambda = 0.75$ (\S\ref{sec:scalar}). Paired differences, 95\% bootstrap CIs; $\star$: excludes zero
(no $\lambda - $Base interval does).
Length kept: $\lambda$'s median length over the student's. $^\dagger$114 free-form items. Questions 0--299, the set with the largest cost of the three; all 1{,}000 in Appendix~\ref{app:mv600}.}
\label{tab:verdict}
\scriptsize
\setlength{\tabcolsep}{3.2pt}
\begin{tabular}{lcccccccc}
\toprule
& & & & & \multicolumn{4}{c}{$\lambda = 0.75$ (\S\ref{sec:scalar})} \\
\cmidrule(l){6-9}
Benchmark & $n$ & Base & Student & Student $-$ Base & Acc. & $-$ Student & $-$ Base & Length kept \\
\midrule
MathVista & 300 & 62.33 & 52.67 & $-9.67$ \ci{-15.67}{-3.67}$^{\star}$ & 61.33 & $+8.67$ \ci{+3.00}{+14.33}$^{\star}$ & $-1.00$ & 83\% \\
MMStar & 300 & 58.67 & 55.33 & $-3.33$ \ci{-8.33}{+2.00} & 58.00 & $+2.67$ \ci{-2.33}{+8.00} & $-0.67$ & 75\% \\
LogicVista & 300 & 42.67 & 35.33 & $-7.33$ \ci{-14.00}{-0.67}$^{\star}$ & 45.33 & $+10.00$ \ci{+4.00}{+16.00}$^{\star}$ & $+2.67$ & 96\% \\
WeMath & 300 & 52.00 & 52.00 & $+0.00$ \ci{-6.33}{+6.33} & 58.00 & $+6.00$ \ci{+0.67}{+11.67}$^{\star}$ & $+6.00$ & 96\% \\
MathVision$^\dagger$ & 114 & 15.79 & 20.18 & $+4.39$ \ci{-3.51}{+12.28} & 20.18 & $+0.00$ \ci{-7.02}{+7.02} & $+4.39$ & 94\% \\
\bottomrule
\end{tabular}
\end{table}
VOLD itself reports that its SFT-only checkpoint is below the base on all eight of its benchmarks, and credits the whole gain to RL. We ran the RL stage (seed 1 on four benchmarks; three seeds on MathVision): the only resolvable gain over the base is on MathVision's free-form questions, only 3.80 points above the cold-start student, too little to credit to RL (Appendix~\ref{app:rl}).

\label{sec:inert}\label{sec:behavior}\emph{What transfers is length and form, and they do not buy accuracy.} The student copies the teacher's length (Table~\ref{tab:models}) and form, down to the cut in truncated traces (Appendix~\ref{app:template}): what it copies is not the content but the template of ``how long to write and where to stop''. This template does not buy accuracy: across a 24-fold span of MathVista decoding budgets, accuracy moves by only 2.33 points; yet between the two ends forty percent of the questions change their answer, 65 of them between right and wrong---win a batch, lose a batch, and the net comes to zero (Appendix~\ref{app:budget}).

\textbf{Takeaway.} The gain is either in the RL stage or cannot be placed in any stage; the cost is paid in the cold-start stage. The two are never in the same place. The transferred template is inert for the total score but not for individual questions: 52.67 does not correspond to a definite set of questions.

\subsection{The Perception Cost Falls on the Image-Requiring Questions}
\label{sec:strata}

\begin{figure}[t]
\centering
\includegraphics[width=\textwidth]{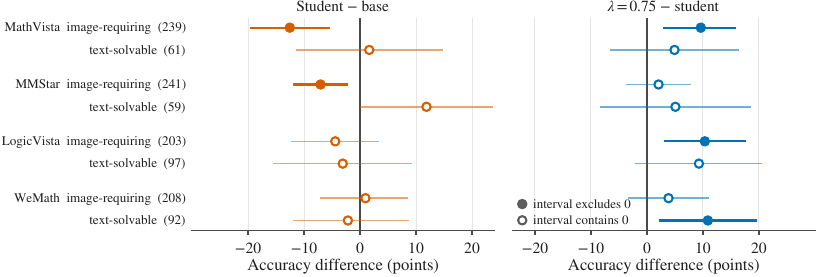}
\caption{Blind-teacher strata: item-paired accuracy differences, 95\% bootstrap
intervals (filled: excludes zero). Left: the student against the
base. Right: $\lambda = 0.75$ against the student (\S\ref{sec:lambda_tradeoff}).}
\label{fig:strata}
\end{figure}

The stratification of \S\ref{sec:blindstrat} is applied here (Figure~\ref{fig:strata}, left), with forcing on as in Table~\ref{tab:verdict}. On MathVista, the student is 12.55 points below the base on the image-requiring questions, and almost no change is measured on the text-solvable ones; MMStar is the example of Eq.~\eqref{eq:strata}. The text-solvable stratum is small, with intervals over twenty points wide, so we claim only that no loss is resolvable there, not a gain. The difference between strata is resolvable on MMStar and marginal on MathVista under these labels; neither survives every relabeling (Appendix~\ref{app:strata}). That is 30 and 17 questions.

\label{sec:damageset}\label{sec:damage}\emph{Are the broken questions always the same set?} We trained five students, differing in teacher and in trace truncation length, and then compared question by question what each of them got wrong. On the set $C$ of 187 MathVista questions the base answers correctly, if the five students erred independently, the expected number of questions answered wrong by at least $k$ of them would be
\begin{equation}
\mathbb{E}[N_{\ge k}] = |C| \cdot \Pr\Bigl(\sum_{a=1}^{5} X_a \ge k\Bigr),
\qquad X_a \sim \mathrm{Bernoulli}(e_a) \text{ independent},
\label{eq:indep}
\end{equation}
where $e_a$ is student $a$'s error rate on $C$ (0.28 to 0.38). In fact the overlap is extremely large: 28 questions are answered wrong by four or more, against only 6.8 expected; 14 by all five, against 0.57 expected, an enrichment of 25 times. MMStar is the same. The teacher changed and the truncation length changed, yet the questions broken are the same set: this is a property of the recipe, not an accident of one training run. These questions (the damage set below) are all very simple: the base answers them with a median length of just 1 word (Appendix~\ref{app:damage}).
\emph{What causes it?}\label{sec:excluded} Of eight candidate explanations, each tested by one direct measurement, none holds (Table~\ref{tab:excluded}). Two stand out. The first is ``there are no images in the training data'': another student, whose 997 training examples each carry an image, likewise drops 7.05 points on MMStar's image-requiring questions. The second is ``the student simply stops looking at the image'': if so, deleting the image should affect it less; the opposite holds: on AMBER descriptions, deleting the image perturbs the student's output distribution more than the base's (mean KL rises from 0.566 to 0.686). The student does not fail to look at the image; it looks and then cannot use it. We call this the \textbf{perception cost}.

\emph{Are the perception cost and hallucination the same thing?} Table~\ref{tab:models} lists the ten models next to the base. Among the seven students, the longer they write, the more they hallucinate ($\rho = +0.893$); yet across the ten models, the longest-writing of which writes 17 times more than the shortest, whether a model writes long shows no resolvable relation to how many points it drops on the image-requiring questions ($\rho = -0.127$, $p = 0.73$). The student taught by Qwen2.5-VL-7B writes only 140 words yet drops 12.97 points; the model whose weights were moved back toward the base (\S\ref{sec:scalar}) writes 922 words and drops only 2.93. Writing more does not mean seeing worse.

\begin{table}[t]
\centering
\caption{Eleven models, one pipeline; the seven students differ only in teacher or
trace cap. Teacher trace: median words. Cost: accuracy $-$
base on the 239 image-requiring MathVista items.}
\label{tab:models}\label{tab:teachers}
\scriptsize
\setlength{\tabcolsep}{4.5pt}
\begin{tabular}{lcccccc}
\toprule
& & \multicolumn{3}{c}{MathVista} & \multicolumn{2}{c}{AMBER} \\
\cmidrule(lr){3-5}\cmidrule(l){6-7}
Model & Teacher trace (words) & Acc. & Cost & Words & Words & CHAIR \\
\midrule
Base (undistilled) & --- & 62.33 & --- & 3 & 79 & 15.38 \\
\midrule
Teacher Qwen3-8B (ours) & 2{,}047 & 52.67 & $-12.55$ & 1{,}107 & 355 & 23.64 \\
Teacher R1-Distill-Llama-8B & 1{,}328 & 47.67 & $-17.15$ & 401 & 196 & 15.02 \\
Teacher Qwen2.5-7B (text-only) & 273 & 55.00 & $-7.95$ & 125 & 91 & 17.10 \\
Teacher Qwen2.5-VL-7B (vis.\ trained) & 260 & 52.00 & $-12.97$ & 140 & 83 & 15.56 \\
\midrule
Qwen3-8B traces cut at 2{,}048 tok.  & 1{,}394 & 53.33 & $-11.72$ & 1{,}170 & 381 & 26.96 \\
\quad\ \ cut at 1{,}024 tok. & 753 & 36.00 & $-29.71$ & 764 & 358 & 26.02 \\
\quad\ \ cut at 512 tok. & 387 & 22.00 & $-42.26$ & 343 & 397 & 27.83 \\
\midrule
Interpolated, $\lambda = 0.25$ & --- & 59.33 & $-5.02$ & 66 & 87 & 15.20 \\
\quad\ \ $\lambda = 0.50$ & --- & 59.67 & $-3.35$ & 206 & 108 & 18.39 \\
\quad\ \ $\lambda = 0.75$ & --- & 61.33 & $-2.93$ & 922 & 184 & 22.43 \\
\bottomrule
\end{tabular}
\end{table}

\textbf{Takeaway. The cost has a location: it falls on the image-requiring questions}, and on one set that the base gets at a glance; the student does not fail to see the image but cannot use it; talking at length brings hallucination, but the perception cost shows no resolvable relation to how long it writes.

\section{Levers One and Two: The First Two Costs Both Come from Length}
\label{sec:cost}

\begin{figure}[t]
\centering
\includegraphics[width=\textwidth]{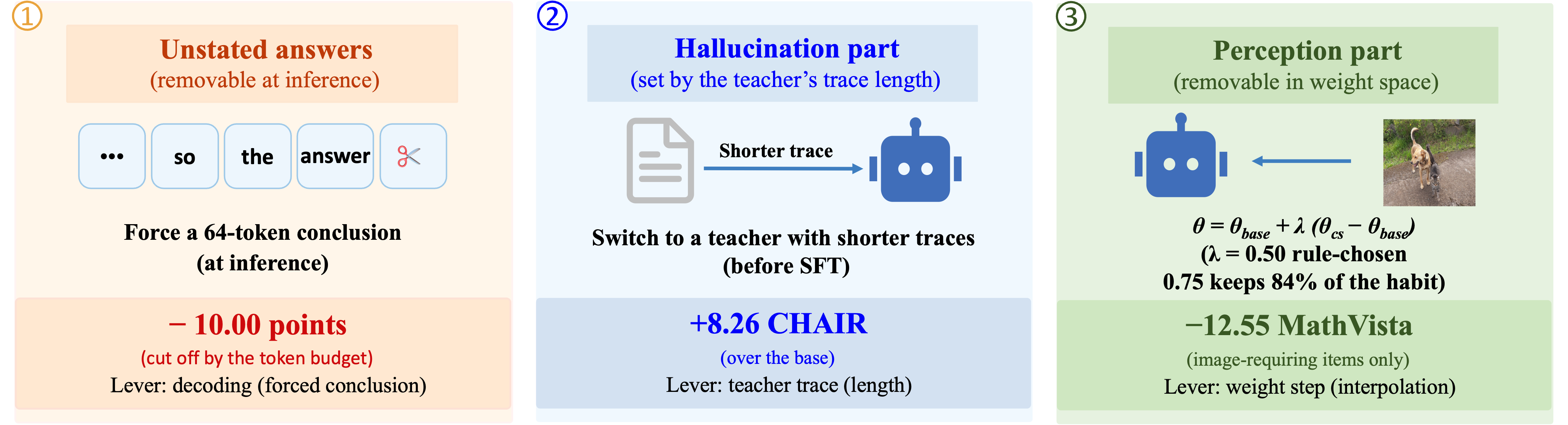}
\caption{Three parts of the cost and their levers. Bottom: \ding{192} MathVista points lost to the budget cut; \ding{193} extra AMBER CHAIR over the base; \ding{194} MathVista points lost on image-requiring questions 0--299.}
\label{fig:parts}
\end{figure}

Each lever mainly moves its own part of the cost (Figure~\ref{fig:parts}). The first two parts both come from the student writing too long, and this section covers them; the third is left to \S\ref{sec:scalar}.

\subsection{Half the Gap Is Locked in Answers Never Stated}
\label{sec:truncation}

Of the three, the first is the cheapest. When the student hits the budget limit, the whole reasoning is often there, missing only the last sentence of conclusion. Write $r$ for the response a model produces within the budget $B$ and $E$ for symmetric extraction; forcing takes effect only when $r$ hits the budget:
\begin{equation}
\hat{y} =
\begin{cases}
E(r) & \text{if } r \text{ ends within } B,\\
E\bigl(r \oplus s \oplus g_{64}(r \oplus s)\bigr) & \text{otherwise,}
\end{cases}
\label{eq:force}
\end{equation}
where $s$ is one fixed closing phrase shared by all five benchmarks (Appendix~\ref{app:config}), and $g_{64}$ is the at most 64 tokens the model continues after it. No retraining, no added data, not a single weight touched.
On MathVista, this brings the student from 42.67\% back to 52.67\%, $+10.00$ points item-paired (interval $[+4.33, +15.67]$), and not one response is left without an extractable answer. Of the 55 questions it turns right, 16 had no answer at all before; the rest changed their answer when forced to conclude at the budget (Appendix~\ref{app:forcing}). The forced run also has a smaller budget (1,536 against 2,048), which alone does not move accuracy (\S\ref{sec:inert}). Taking the base as reference, the gap shrinks from 19.00 points to 9.67 (both sides unforced, then both forced)---half of the gap closes with no change in ability, once an answer is forced at the budget.
The lever is picky, and that is its value: on a model that finishes speaking, it moves MathVista by $+0.67$ and MMStar by $-0.33$. So it can stay on: where there is something to recover it recovers half, and elsewhere it barely moves.

\subsection{Hallucination Follows Word Count, and Word Count Is Given by the Teacher}
\label{sec:verbosity}

\label{sec:teacher}The student hallucinates more than the base on AMBER: CHAIR rises from 15.38 to 23.64, a paired difference of $+8.26$ points (interval $[+7.13, +9.38]$), and its responses are much longer.
More hallucination and longer responses are directly linked. Looking across, the seven students of Table~\ref{tab:models} hallucinate more the longer they write ($\rho = +0.893$); looking along, the same model hallucinates less as soon as it writes a few words fewer (for all six models of four families; Appendix~\ref{app:truncate}); and the student--base pair is the same: with both generation budgets pressed down to 110 tokens, the student's extra hallucination is only $+2.48$ points ($[+1.36, +3.59]$), and the rest is brought by talking more. Who gives this length?
Word count is given by the teacher. The first four students of Table~\ref{tab:models} differ only in the teacher: the four teachers' trace lengths and the students' AMBER word counts are in exactly the same order ($\rho = +1.000$, $n = 4$), and changing the teacher moves the student's CHAIR by 8.62 points, more than the whole cost. For the student brought up by the reasoning teacher with the shortest traces (R1-Distill-Llama-8B~\citep{deepseekr1}), the cost falls from 8.26 points to $-0.36$, with the interval $[-1.55, +0.77]$ enclosing zero; on the image-requiring questions it drops 4.60 points more than our student, which is not resolvable (Table~\ref{tab:levers}).

Is it the teacher's visual training? No: for two teachers that differ only in visual training, the gap between their students cannot be separated from zero once both are cut to 110 tokens (Appendix~\ref{app:truncate}). The advantage the visually trained teacher enjoys is mostly that it talks less, not its visual training.
Nor can cutting traces replace it: students of truncated traces hallucinate more (Table~\ref{tab:models}).

\textbf{Takeaway. This cost is not an inherent property of distillation; it is chosen along with the teacher.} Removing it takes no new architecture or data, only the same SFT run with a teacher that talks less.

\section{Lever Three: One Scalar Removes the Perception Cost}
\label{sec:scalar}

Neither of the first two levers reaches the perception cost: it shows no resolvable relation to length (\S\ref{sec:damage}). But this cost was caused by the cold start's weight update, so we go back into the weights to find it: mixing the weights before and after distillation by one scalar, with no retraining. Moving the student's weights back toward the base by one scalar is what we call behavior-preserving interpolation (BPI). Interpolation itself is an existing tool, and reasoning is known to change in stages along it~\citep{revisitinterp2025}; what we add is picking the point by where the cost lands.

\subsection{Along the Line, the Perception Cost Is Recovered First and the Reasoning Habit Returns Later}
\label{sec:lambda_family}

Every parameter, the vision tower included, is averaged with the same ratio $\lambda$, the weight on the student's side ($\lambda = 0$ is the base, $\lambda = 1$ the student):
\begin{equation}
\theta_\lambda = \theta_{\mathrm{base}} + \lambda\,(\theta_{\mathrm{cs}} - \theta_{\mathrm{base}})
\label{eq:bpi}
\end{equation}
The reasoning habit below is response length; it buys no accuracy (\S\ref{sec:inert}), but it is where the subsequent on-policy distillation starts~\citep{vold2025}. We take one model each at $\lambda = 0.25$, $0.50$, and $0.75$ and measure them under the protocol of Table~\ref{tab:verdict}; the line is drawn in Figure~\ref{fig:lambda} (Appendix), with its numbers in Table~\ref{tab:models}.
\emph{The perception cost is recovered early.} On MathVista, every one of the three interpolated models is more accurate than the student, and between them and the base, all three show no resolvable difference. This is already so at $\lambda = 0.25$.
\emph{The reasoning habit comes much later.} The median response at $\lambda = 0.25$ is only 66 words: its accuracy is already back at the base's level, but its way of writing is still almost the base's. Stopping here, the perception cost is recovered, but the reasoning habit learned by distillation is lost along with it; only $\lambda = 0.75$ comes back to 922 words.
\emph{So the rule for picking the point is not ``which recovers the most accuracy''}: all three recover it. The rule takes the point closest to the student that is resolvably above the student and not resolvably below the base on image-requiring questions; here that is $\lambda = 0.75$, which also keeps the habit. On a selection set of 300 further MathVista questions, however, $\lambda = 0.75$ is not above the student ($-1.67$) and the rule picks $\lambda = 0.50$. We evaluated both on a test set of 400 questions used for no choice (Appendix~\ref{app:mv600}): $\lambda = 0.50$ is 8.00 points above the student ($[+3.00, +13.25]$) with no resolvable perception cost, but keeps only 18\% of the habit (194 words); $\lambda = 0.75$ keeps 84\% and is 5.00 above the student ($[+0.50, +9.50]$), also with no resolvable cost. We call the first the rule-chosen point and the second the behavior-preserving point; \S\ref{sec:lambda_tradeoff}--\ref{sec:lambda_amber} analyse the latter.

\textbf{Takeaway.} The field has always tied these two together: if the student is to learn the teacher's reasoning habit, the perception cost must be accepted. Were they tied, both would retreat together toward the base; in fact the perception cost is recovered first while the reasoning habit remains. \textbf{The two can be separated, and separating them takes only adjusting one number, with no retraining.}

\subsection{The Recovered Points Land on the Broken Questions}
\label{sec:lambda_tradeoff}

\emph{What exactly did $\lambda = 0.75$ do?} First read it the way the field reads now (the last four columns of Table~\ref{tab:verdict}): on the average over a whole benchmark, it is above the student on MathVista, LogicVista, and WeMath, all three resolvable; against the base, all five benchmarks show no resolvable difference: on MathVista it is only 1.00 point lower, while the student is 9.67 lower. By this instrument, only one conclusion can be drawn---it undid the cold-start step. Yet it keeps 75\% to 96\% of the student's response length, and a model whose training had been undone would not look like this. The average cannot read what it actually moved.
\emph{On which questions did it return the points?} Apply the stratification of \S\ref{sec:strata} unchanged to $\lambda = 0.75$ (Figure~\ref{fig:strata}, right). On MathVista's 239 image-requiring questions, $\lambda = 0.75$ is 9.62 points above the student; on the 61 text-solvable ones no difference is measured. And where the student is 12.55 points below the base on the image-requiring questions, $\lambda = 0.75$ is only 2.93 below ($[-9.21, +3.35]$, no resolvable difference from the base), less than a quarter of the original remaining. On MathVista, the recovered points are resolvable only on the image-requiring stratum, though the difference between strata is not; on other benchmarks averaging brings back more than the cost, and on MMStar the recovery is not resolvable (Appendix~\ref{app:bpi}). Where it lands shows at the level of single questions.
\emph{Could it just be a little better everywhere?} The 28 broken questions of \S\ref{sec:damage} allow a direct check. The base is at 100\% by definition, the student at 7\%, $\lambda = 0.75$ at 46\%, $\lambda = 0.50$ at 50\%, $\lambda = 0.25$ at 71\%---the further toward the base, the more comes back; while the benchmark average cannot tell these three points from the base, hiding the cost that remains here. As a control, take the 67 questions that no student broke: $\lambda = 0.75$, $0.50$, and $0.25$ are at 97\%, 91\%, and 93\%. One side rises from 7\% to 46\%, the other falls only three points from 100\%: what this scalar restores is the set of broken questions, not all questions lifted together. The perception cost has an address, and the way to remove it recognizes this address too.

\textbf{Takeaway. The same model and questions, different instruments: the benchmark average reads ``it did nothing'', the repaired instruments ``it gave back the questions the cold start broke''.}

\subsection{The Perception Cost Leaves, and Most of the Hallucination Stays}
\label{sec:lambda_amber}

If the perception cost and hallucination were the same thing, the two should improve together toward the base. On AMBER, only one of the two came back: the CHAIR of $\lambda = 0.75$ is 7.05 points above the base ($[+5.97, +8.12]$), against 8.26 for the student---at this point it already shows no resolvable difference from the base on the image-requiring questions, yet 85\% of the hallucination increase remains; it comes down only at $\lambda = 0.50$, and at $\lambda = 0.25$ it shows no resolvable difference from the base. Length falls with it (Table~\ref{tab:models}). $\lambda = 0.75$ is the one picked to keep the reasoning habit: keep the length, and the hallucination is kept. The correlation of \S\ref{sec:damage} is observation; this is intervention---the same scalar takes the perception cost away and leaves 85\% of the hallucination. Moving hallucination takes a change of teacher (\S\ref{sec:verbosity}); at the point that keeps the reasoning habit, changing the coefficient removes only 15\% of it. Three levers, each mainly moving one thing, the third at the behavior-preserving point (Table~\ref{tab:levers}): the whole evidence for ``the cost is three things''.

\subsection{Another Model Family, the Same Conclusions}
\label{sec:gemma}

\begin{table}[t]
\centering
\caption{Gemma-3-4B, the same teacher and recipe. $\star$: the 95\% interval excludes zero.}
\label{tab:gemma}
\footnotesize
\begin{tabular}{lcc}
\toprule
& Student $-$ base & Interpolated $-$ student ($\lambda = 0.75$ / $0.50$) \\
\midrule
MathVista & $-1.00$ & $+1.00$ / $+3.33$ \\
MMStar & $-4.67$ & $+7.00^{\star}$ / $+1.00$ \\
LogicVista & $+2.00$ & $+2.67$ / $+8.67^{\star}$ \\
WeMath & $-13.67^{\star}$ & $+6.33^{\star}$ / $+5.00$ \\
AMBER CHAIR & $+7.93^{\star}$ & $-2.67^{\star}$ / $-4.00^{\star}$ \\
\bottomrule
\end{tabular}
\end{table}

All the results above come from Qwen2.5-VL-3B; we redo the study with Gemma-3-4B~\citep{gemma3}, which differs from Qwen in language-model family, vision encoder, and image tiling. The teacher's traces and the training recipe are unchanged (learning rate $5\times10^{-5}$, batch size 256, three epochs, vision tower frozen; Appendix~\ref{app:gemma}), and the evaluation protocol is that of Table~\ref{tab:verdict}. Table~\ref{tab:gemma} gives the results, which agree with the three conclusions on Qwen.
(1)~\emph{Distillation brings no gain.} On none of the four accuracy benchmarks is the student resolvably above the base.
(2)~\emph{The cost is still there.} The student's accuracy is 13.67 points below the base on WeMath, and its hallucination rate on AMBER is 7.93 points above the base, nearly the same as Qwen's 8.26.
(3)~\emph{Interpolation works.} On MMStar, LogicVista, and WeMath the interpolated models are resolvably more accurate than the student, and the hallucination rate also falls resolvably, by 2.67 points at $\lambda = 0.75$ and 4.00 at $\lambda = 0.50$.
With the model family changed, the conclusions of this paper still hold.

\section{Related Work}
\label{sec:related}

\textbf{Reasoning length and accuracy.} On text-only tasks, longer reasoning can lower accuracy, and models abandon answers they had right~\citep{inversescaling2025,mindyourstep2024,morethinking2025}; \S\ref{sec:inert} sees the abandoning happen on multimodal tasks, offset by as many wrong answers turning right. \citet{beyondaccuracy2026} split ``whether the answer is completed'' out of accuracy on text tasks, and our first cost is this term in multimodal distillation; removing it uses the budget forcing of s1~\citep{s12025}, only its cutting end: not to compute more, but to let the student say the answer it never stated.
\textbf{Hallucination.} The longer the reasoning chain, the more the hallucination~\citep{morethinkinglessseeing2025,contextdep2025}; overly detailed training targets keep a model writing past what it sees~\citep{lessismore2024}; long teacher traces teach talkative students~\citep{compressdistill2025}, and small students learn better from shorter ones~\citep{smallmodels2025}. \S\ref{sec:verbosity} joins these into one chain. Evaluation usually controls length away~\citep{measurers2024,lehace2024,cceval2023}: right for comparing models' tendencies, but for what a recipe costs, it controls away what is measured.

\textbf{Perception cost.} Text-only cold starts are also reported to help multimodal reasoning~\citep{revisualr12025,xreasoner2025}; with the instruments repaired, VOLD's cold start shows no measurable gain. That the student sees worse is known: VOLD~\citep{vold2025} itself reports its MMStar perception score falling from 58.4 to 54.4, a ``perception-reasoning trade-off'' long documented; even with the vision encoder frozen, fine-tuning a multimodal model loses visual ability~\citep{zhai2023}, and on-policy distillation loses visual grounding, restored by gradient steering with retraining~\citep{vgs2025}. The usual explanation is that a long reasoning chain stops looking at the image~\citep{hidetosee2025,morethought2025,tvc2025,looklight2026}, but the perception cost shows no resolvable relation to how long the student writes (\S\ref{sec:damage}). These works report only its size, not where it falls, and their remedies all retrain~\citep{hidetosee2025,morethought2025,seeingthinking2026}. Answering without the image is not new: MMStar and MMMU-Pro~\citep{mmstar,mmmupro2025} use it to build vision-dependent benchmarks, MathVerse~\citep{mathverse2024} and \citet{cotspatial2025} to expose reliance on text, describing a model or benchmark; we use it for attribution, giving the cost an address (image-requiring questions) and a retraining-free remedy (one scalar, \S\ref{sec:scalar}).

\textbf{Weight interpolation.} Averaging fine-tuned weights back toward the start is a known way to recover what fine-tuning lost~\citep{wiseft2022,warp2024,alignmenttax2024,farn2025merging}, or scaling task vectors~\citep{taskarith2023,lines2025}; interpolating between an Instruct and a Thinking model, reasoning likewise appears in stages along the coefficient~\citep{revisitinterp2025}. Closest to ours is \citet{bringreason2025}: no distillation, directly merging a reasoning LLM's weights into a VLM. We use the simplest, across modalities, choosing the point on a selection set (\S\ref{sec:scalar}).

\textbf{How this work relates to these.} The works above and ours observe the same phenomenon: as reasoning chains grow longer, models see worse and hallucinate more. This paper goes a step further. It not only confirms that the cost exists but finds where it comes from, splitting it into three parts: answers never stated come from the decoding budget, hallucination comes from the length of the teacher's traces, and the perception cost, unrelated to length, falls only on image-requiring questions (\S\S\ref{sec:capability}--\ref{sec:scalar}). The question thus changes from ``should long reasoning be used'' to ``how can the reasoning be had without paying the cost''. Along this direction, transferring a language model's abilities into a multimodal model need not come at the expense of the abilities it already has: abilities beyond reasoning can likewise be transferred by first finding where the cost comes from and then removing it piece by piece.

\section{Discussion and Conclusion}
\label{sec:discussion}

\textbf{Whether these three levers carry over to other recipes.} It depends on whether the cause each acts on is specific to this student. The first two are not. Where a model stops is set by the decoding budget, which every reason-then-answer evaluation runs into; how long the student writes is set by the teacher's traces, which every distillation on ready-made traces inherits; and both numbers are in the recipe author's hands. The third is different: it works only if this training did not go far in weight space, and this distance can be measured. The student's language part comes from a text-only model that could not see images; its ability to see was added by one transformation, which moved the weights by 38\%, 35 times as far as instruction tuning of the same backbone; our cold start moved them only 3.5\%, so the precondition is met. To use BPI on another recipe, measure this number first.

\textbf{Our levers compose with visual-anchor methods.} Another line of work adds finer-grained visual anchors, such as points or regions, to the reasoning traces used in training, and reports positive results~\citep{pointrft2025,grit2025,gcot2025}. They change the training data or objective, while our levers act at inference, in trace selection, and on the weights after training, so the two compose. Blind-teacher stratification can test whether such a method truly works: if the points it recovers fall on image-requiring questions, it repaired the perception cost, not merely the total score.

\textbf{What else this split implies.} Two implications follow: BPI should apply unchanged to the RL checkpoint (Appendix~\ref{app:drift}), and a shorter-trace teacher plus weight averaging should remove both costs (\S\ref{sec:damage}).

\label{sec:conclusion}Under repaired instruments, distilling a text-only teacher into a VLM buys no measurable accuracy at the cold start, and its cost falls on image-requiring questions. This cost has been taken as the price of reasoning, yet each of its three parts comes off on its own---a forced conclusion, a shorter-trace teacher, one weight-averaging ratio: none of them is what reasoning itself costs.

\subsection*{AI use statement}

We conceived the research questions, designed the experiments, and formed the
hypotheses, claims, and interpretations in this paper. We made the methodological
decisions, drew Figures~\ref{fig:mechanism} and~\ref{fig:parts}, and take full responsibility for the content. We
used generative AI tools as assistants in two places. In the experiments, we used an
AI coding assistant to help write evaluation, analysis, and plotting scripts, which we
reviewed and tested, and we recomputed every reported number from raw model outputs.
In writing, we laid out the claims, the evidence for each, and the structure in a
written plan, used an AI assistant to help turn that plan into prose, and then reviewed
and revised every sentence ourselves.

\subsection*{Reproducibility statement}

\S\ref{sec:setup} states the models, benchmarks, and statistical conventions that
govern every comparison, and \S\ref{sec:measurement} the three instruments;
Appendix~\ref{app:config} gives the training and evaluation configuration and
Appendix~\ref{app:stats} the statistical details. Code, the
evaluation protocol, all raw predictions, and the interpolated checkpoints will
be released.

\subsection*{Ethics statement}

This work evaluates object hallucination and reasoning accuracy in
vision-language models on public benchmarks (AMBER, POPE, MathVista, MMStar,
LogicVista, WeMath, MathVision) and involves no human subjects and no new data
collection. Our findings concern measurement practice: commonly reported
hallucination and accuracy numbers depend on response length and on the answer
extractor, and uncorrected they can overstate or understate the reliability of
deployed systems.

\bibliography{refs}
\bibliographystyle{iclr2027_conference}

\appendix

\FloatBarrier
\section{Setup Details}
\label{app:setup}

\subsection{Configuration}
\label{app:config}

Table~\ref{tab:config} lists every setting the main text relies on. All
capability claims concern the cold-start step, which was trained once.

\begin{table}[h]
\centering
\caption{Training and evaluation configuration.}
\label{tab:config}
\footnotesize
\begin{tabular}{p{4.2cm}p{8.9cm}}
\toprule
\multicolumn{2}{l}{\textit{Models}} \\
Base (student initialization) & Qwen2.5-VL-3B-Instruct \\
Teacher & Qwen3-8B, prompted with text only \\
\midrule
\multicolumn{2}{l}{\textit{Cold start (supervised fine-tuning)}} \\
Prompts & open-r1/Mixture-of-Thoughts, text only \\
Teacher traces & 52{,}028; median 2{,}997 tokens (2{,}047 words) \\
Trainer & verl 0.10.0.dev SFT trainer, full fine-tuning \\
Learning rate / global batch / max length & $5\times10^{-5}$ / 256 / 8{,}192 tokens \\
Epochs / steps / seed / runs & 3 / 612 / 1 / 1 \\
Vision tower & 0 of its 390 parameter tensors differ from the base \\
\midrule
\multicolumn{2}{l}{\textit{Reinforcement learning (from the student)}} \\
Prompts & ORZ-Math-57k: 56{,}878 text-only math problems \\
Algorithm / reward & GRPO / rule-based answer correctness \\
On-policy distillation & From the teacher, reverse KL on its top-64 tokens, coefficient $10^{-3}$, conditioned on the task reward \\
Steps / prompts per step / rollouts per prompt & 60 / 64 / 5 \\
Actor learning rate / temperature & $6\times10^{-6}$ / 1.0 \\
Clip ratio (low, high) / KL loss / entropy bonus & 0.2, 0.3 / none / none \\
Max prompt / response length & 1{,}024 / 7{,}168 tokens \\
Seeds & 3 \\
Vision tower & 0 of 390 parameter tensors differ from the base, in all three checkpoints \\
\midrule
\multicolumn{2}{l}{\textit{Evaluation}} \\
Decoding & Greedy \\
Accuracy benchmarks & MathVista, MMStar, LogicVista, WeMath, MathVision; the first 300 items of each (on MathVision, the 114 free-form items among them) \\
Generation budget & 1{,}536 new tokens (the unforced student run of \S\ref{sec:capability}: 2{,}048) \\
Forced conclusion & If the budget is reached, append ``\texttt{Wait, I have spent enough time. The final answer is \textbackslash boxed\{}'' and generate up to 64 more tokens \\
Hallucination & AMBER generative split: 1{,}004 images, prompt ``Describe this image.'', 512 new tokens (110 in the budget-matched runs), not forced; descriptions within two tokens of the cap: base 4 of 1{,}004, student 394, R1-Distill-Llama-8B teacher 16, Qwen2.5-7B and Qwen2.5-VL-7B teachers 0, traces cut at 2{,}048 / 1{,}024 / 512 tokens 483 / 419 / 348, $\lambda = 0.25$ / $0.50$ / $0.75$ 1 / 11 / 95; CHAIR with exact object matching \\
Hardware & 2 $\times$ NVIDIA H200 \\
\bottomrule
\end{tabular}
\end{table}

\subsection{Statistical Conventions}
\label{app:stats}

Every comparison is paired: two models are compared on the same items
(accuracy) or on the same images (AMBER). Intervals are 95\% percentile
bootstrap intervals that resample items (3{,}000 resamples) or images (2{,}000).
A difference is \emph{resolvable} when its interval excludes zero, and we do not
read an unresolvable difference as zero.

A CHAIR difference is the difference of two pooled CHAIR values, hallucinated
objects over generated objects, each summed over the paired images. Every CHAIR
difference in the paper is therefore the difference of two CHAIR values that
appear in the tables. The three interpolation intervals of \S\ref{sec:lambda_amber}
resample 20 fixed blocks of images instead of single images, because those runs
were scored block by block.

Permutation tests shuffle the group label 10{,}000 times and report the share of
shuffles at least as extreme as the observed statistic. They are used for the
response-length comparison of the damage set and for the ten-model rank
correlation of \S\ref{sec:damage}.

\FloatBarrier
\section{The Three Instruments}
\label{app:instruments}

\subsection{The Extractor}
\label{app:extractor}
\label{app:pope}

\S\ref{sec:extractor} reports that an extractor tuned to reasoning templates
misread the base four times, each time in favor of the student.
Table~\ref{tab:extractor} lists the four cases. In each, the extractor read the
student's \texttt{\textbackslash boxed\{\}} answers but left a share of the base's
direct answers unread, and an unread answer counts as wrong. Symmetric extraction
reads both models with one fixed set of answer forms.

\begin{table}[h]
\centering
\caption{The same extraction defect, four times. Unread counts are out of 300
items (600 on POPE) under the extractor in use before the repair.}
\label{tab:extractor}
\footnotesize
\setlength{\tabcolsep}{4pt}
\begin{tabular}{p{1.6cm}p{4.6cm}p{1.9cm}p{4.7cm}}
\toprule
Benchmark & Base answers the extractor did not read & Unread (base / student) & Effect of symmetric extraction \\
\midrule
MathVista & Chinese option markers; spelled-out numbers (\emph{Zero}, \emph{Two}); ``answer is: (B)'' & --- & Base (unforced) 58.67 $\to$ 61.67; student (forced) 52.67 $\to$ 52.67 \\
POPE & One refusal template, ``there is no existence of X in the image description'' & 173 / 69 & Student $-$ base: $-6.42 \to -2.76$ (Table~\ref{tab:pope}) \\
LogicVista & Direct answers in forms not on the extractor's list & 57 / 3 & Base 33.00 $\to$ 42.67; student 35.33 $\to$ 35.33. A $+2.33$ gain becomes $-7.33$ \\
WeMath & The same; typically a direct answer followed by ``the correct answer is: D'' & 105 / 1 & Base 41.67 $\to$ 52.00; student 52.00 $\to$ 52.00. A $+10.33$ gain becomes $0.00$ \\
\bottomrule
\end{tabular}
\end{table}

POPE~\citep{pope} shows how far such choices can move a result (Table~\ref{tab:pope}). The
base's 173 template responses split 87 \emph{yes} and 86 \emph{no} in the ground
truth, so the template carries no answer; the student never produces it. The
repaired extractor also reads \texttt{\textbackslash boxed\{Yes\}} and a
sentence-final \emph{yes} or \emph{no}, forms only the student writes. Depending on
which choices a scorer makes, the same responses put the student anywhere from
8.33 points ahead of the base to 6.42 behind. POPE therefore carries no claim in
this paper.

\begin{table}[h]
\centering
\caption{POPE, the same two sets of responses scored six ways (600 items).
\emph{Parsed only} drops unread answers from the denominator; \emph{all items}
counts them as wrong. Each row adds one change to the row above.}
\label{tab:pope}
\footnotesize
\begin{tabular}{lcccccc}
\toprule
& \multicolumn{3}{c}{Parsed only} & \multicolumn{3}{c}{All items} \\
\cmidrule(r){2-4}\cmidrule(l){5-7}
Reading & Base & Student & $\Delta$ & Base & Student & $\Delta$ \\
\midrule
Extractor before repair & 59.72 & 53.30 & $-6.42$ & 42.50 & 47.17 & $+4.67$ \\
$+$ repaired extractor & 59.72 & 54.08 & $-5.64$ & 42.50 & 50.83 & $+8.33$ \\
$+$ template read as \emph{no} & 56.83 & 54.08 & $-2.76$ & 56.83 & 50.83 & $-6.00$ \\
\bottomrule
\end{tabular}
\end{table}

The second principle of symmetric extraction, that an answer must be stated rather
than merely present, comes from an earlier MathVista scorer. It credited an answer
whenever the normalized gold string appeared anywhere in the response, so a gold
answer of ``1'' matched any ``1'' in a reasoning trace. On the base, 13.5 of the
40.9 accuracy points it received under that scorer, a third, came from this
containment alone.

The fixed set of accepted answer forms is \verb|\boxed{}|, option letters, Chinese
option markers, spelled-out numbers (\emph{Zero}, \emph{Two}), ``answer is (B)'',
``the correct answer is: D'', and a concluding phrase (``the answer / option /
conclusion / choice is X''). The last answer stated in the response is taken, and
substring containment is never used.

Free-form items (the free-form MathVista items and the MathVision free-form items)
are read in order: (1) the content of the last \verb|\boxed{}|; (2) if there is none,
the number in an ``answer / result / value is X'' phrase; (3) if there is none, the
last number in the response; (4) if the response contains no number at all, a
spelled-out number at its end (\emph{two}). The extracted answer is compared with the
gold answer after normalization; when both are numbers, they are compared after
rounding to the gold answer's number of decimal places. The rules are the same for
every model.

These rules read every answer that is written. Table~\ref{tab:ffsteps} counts the step
that reads each free-form answer. Every student answer is read by step (1), because
forcing ends each response with \verb|\boxed{}|. The base answers briefly, so its answer
is usually the whole response and is read by step (3). No response that reaches step
(2) states two different answers, so the result does not depend on which one is taken.

\begin{table}[h]
\centering
\caption{The step that reads each free-form answer (counts).}
\label{tab:ffsteps}
\footnotesize
\begin{tabular}{lcccc}
\toprule
& Free-form items & (1) \verb|\boxed{}| & (2) ``answer is X'' & (3) last number \\
\midrule
MathVista, base & 137 & 4 & 4 & 121 \\
MathVista, student & 137 & 137 & 0 & 0 \\
MathVista, $\lambda = 0.75$ & 137 & 120 & 3 & 14 \\
MathVision, base & 114 & 38 & 8 & 66 \\
MathVision, student & 114 & 114 & 0 & 0 \\
MathVision, $\lambda = 0.75$ & 114 & 112 & 0 & 2 \\
\bottomrule
\end{tabular}
\end{table}

VOLD's conclusion that the student has no hallucination cost on HallusionBench holds only when ``counting only the responses that can be read'' ($-0.12$); scored under the convention it was published with---unreadable counts as wrong---the gap is $-1.68$, and these 1.68 points come entirely from the student's unreadable responses. The student writes long, is truncated more, and has more unreadable responses.

\subsection{Scoring with VOLD's Own Pipeline}
\label{app:vold}

VOLD scores with VLMEvalKit and a GPT-4o-mini judge. We rescore the same responses
of the main text with the same tools (VLMEvalKit commit \texttt{aeace21}, judge
\texttt{gpt-4o-mini-2024-07-18}): base, student, and $\lambda = 0.75$, on the first
300 items of each benchmark and the 114 free-form MathVision items. MMStar's default
judge, \texttt{chatgpt-0125}, has been retired, so we use the same GPT-4o-mini;
for MMStar we also report VLMEvalKit's built-in rule matcher.

\begin{table}[h]
\centering
\caption{The same responses, scored two ways. $\star$: the 95\% item-paired bootstrap
interval excludes zero.}
\label{tab:vold}
\scriptsize
\setlength{\tabcolsep}{3pt}
\begin{tabular}{llcccccc}
\toprule
Benchmark & Scoring & Base & Student & $\lambda=0.75$ & Student $-$ base & $\lambda$ $-$ student & $\lambda$ $-$ base \\
\midrule
MathVista & VOLD pipeline & 61.33 & 53.00 & 59.33 & $-8.33^{\star}$ & $+6.33^{\star}$ & $-2.00$ \\
 & Symmetric & 62.33 & 52.67 & 61.33 & $-9.67^{\star}$ & $+8.67^{\star}$ & $-1.00$ \\
MMStar & VOLD pipeline & 59.67 & 53.00 & 57.00 & $-6.67^{\star}$ & $+4.00$ & $-2.67$ \\
 & Symmetric & 58.67 & 55.33 & 58.00 & $-3.33$ & $+2.67$ & $-0.67$ \\
LogicVista & VOLD pipeline & 43.33 & 30.33 & 45.33 & $-13.00^{\star}$ & $+15.00^{\star}$ & $+2.00$ \\
 & Symmetric & 42.67 & 35.33 & 45.33 & $-7.33^{\star}$ & $+10.00^{\star}$ & $+2.67$ \\
WeMath & VOLD pipeline & 52.00 & 41.00 & 51.33 & $-11.00^{\star}$ & $+10.33^{\star}$ & $-0.67$ \\
 & Symmetric & 52.00 & 52.00 & 58.00 & $0.00$ & $+6.00^{\star}$ & $+6.00$ \\
MathVision & VOLD pipeline & 14.04 & 15.79 & 19.30 & $+1.75$ & $+3.51$ & $+5.26$ \\
 & Symmetric & 15.79 & 20.18 & 20.18 & $+4.39$ & $0.00$ & $+4.39$ \\
\bottomrule
\end{tabular}
\end{table}

\emph{Both ways of scoring give the same conclusions.} On no benchmark is the student
resolvably above the base; interpolation is resolvably above the student on
MathVista, LogicVista, and WeMath; and against the base, interpolation shows no
resolvable difference on any benchmark.

\emph{The original pipeline is itself partial.} VLMEvalKit's built-in rule for MMStar
recognizes only short direct answers. On the same responses it reads the base at
54.33\%, the student at 0.33\%, and $\lambda = 0.75$ also at 0.33\%. With the
GPT-4o-mini judge, the items on which it disagrees with symmetric extraction
concentrate on the student's side (Table~\ref{tab:vold_disagree}). On the student's
side these items are all forced conclusions: the student stated the right answer at
the budget, and the judge marked it wrong.

\begin{table}[h]
\centering
\caption{Items the GPT-4o-mini judge marks wrong and symmetric extraction marks right,
out of 300 (in parentheses: how many of them are forced conclusions).}
\label{tab:vold_disagree}
\footnotesize
\begin{tabular}{lccc}
\toprule
& Base & Student & $\lambda = 0.75$ \\
\midrule
MathVista & 5 (0) & 11 (11) & 7 (7) \\
LogicVista & 1 (0) & 22 (22) & 4 (4) \\
WeMath & 1 (0) & 37 (37) & 22 (22) \\
\bottomrule
\end{tabular}
\end{table}

\subsection{The Matcher}
\label{app:matcher}

AMBER's reference implementation decides whether a generated word names an
annotated object by word-vector similarity with a threshold of 0.8 (its default). Under that
rule a hallucinated \emph{dog} is excused whenever the image contains a \emph{cat},
since the two words have a similarity of 0.802. Our rule lets an exact match decide
first and falls back to similarity (at 0.75) only for words on neither list.
The fallback decides at most 16 of the 3{,}644 to 7{,}134 object words a model
generates; setting it to 0.8 as well moves no model's CHAIR by more than 0.18, and
the student's excess over the base from 8.26 to 8.29. What separates the two rules
is the order of the checks, not the threshold. Open-vocabulary metrics such as
ALOHa~\citep{aloha2024} likewise match objects by semantic similarity.
Table~\ref{tab:protocol} scores the same responses under both rules.

\begin{table}[h]
\centering
\caption{CHAIR under AMBER's similarity matching and under exact matching, on the
same responses to all 1{,}004 AMBER images. Similarity matching lowers CHAIR by
3.64 to 4.25 points on every model, while CHAIR itself ranges from 12.27 to 24.34,
so the offset is close to a constant: the student's excess over the base is 8.48 under
similarity matching and 8.26 under exact matching. Both rules see the same generated objects,
so coverage does not change.}
\label{tab:protocol}
\footnotesize
\setlength{\tabcolsep}{4pt}
\begin{tabular}{lccccc}
\toprule
& Objects & \multicolumn{2}{c}{Hallucinated objects} & \multicolumn{2}{c}{CHAIR} \\
\cmidrule(lr){3-4}\cmidrule(l){5-6}
Model & generated & similarity & exact & similarity & exact \\
\midrule
Qwen2.5-VL-3B (base) & 4{,}778 & 532 & 735 & 11.13 & 15.38 \\
Student & 6{,}209 & 1{,}218 & 1{,}468 & 19.62 & 23.64 \\
Qwen2.5-VL-7B & 4{,}572 & 384 & 561 & 8.40 & 12.27 \\
LLaVA-1.5-7B & 3{,}644 & 473 & 620 & 12.98 & 17.01 \\
SmolVLM & 5{,}627 & 1{,}061 & 1{,}266 & 18.86 & 22.50 \\
InternVL2.5-8B & 6{,}969 & 1{,}423 & 1{,}696 & 20.42 & 24.34 \\
\bottomrule
\end{tabular}
\end{table}

\subsection{Blind-Teacher Stratification}
\label{app:strata}

\begin{figure}[h]
\centering
\includegraphics[width=\textwidth]{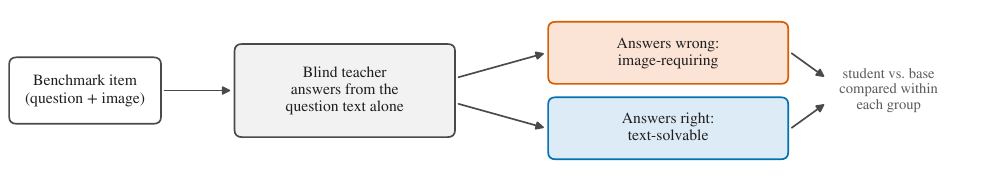}
\caption{Blind-teacher stratification. The teacher answers every question from
its text alone. Items it answers wrong are image-requiring; items it answers
right are text-solvable. The two groups are compared separately
(\S\ref{sec:strata}). Splits: MathVista 239/61, MMStar 241/59, LogicVista
203/97, WeMath 208/92, fixed before the comparisons of the main text and shared by every model.}
\label{fig:stratify}
\end{figure}

Figure~\ref{fig:stratify} sketches the procedure. The blind teacher answers 20.33\% of MathVista, 32.33\% of LogicVista and 30.67\% of
WeMath correctly, above the chance rate of guessing among the offered options
(17.67\%, 23.21\% and 22.23\%; free-form items count as zero). On MMStar, a
benchmark built so that text alone cannot answer it, it answers 19.67\%, below the
25\% chance of four options: there the text-solvable stratum is mostly items the
teacher guessed right. Table~\ref{tab:blind} tests the difference between the two
strata directly, shuffling the stratum labels 10{,}000 times. Under these labels, the student's cost is
resolvably larger on image-requiring items on MMStar and marginal on MathVista; on
LogicVista and WeMath, where the student has no resolvable cost in either stratum,
there is no difference. The recovery at $\lambda = 0.75$ is not resolvably
concentrated by stratum on any benchmark; its concentration shows at the level of
single questions (\S\ref{sec:lambda_tradeoff}).

\begin{table}[h]
\centering
\caption{Blind-teacher strata: the teacher's blind accuracy against chance, and a
permutation test of the difference between strata (image-requiring minus
text-solvable, in points).}
\label{tab:blind}
\footnotesize
\setlength{\tabcolsep}{4pt}
\begin{tabular}{lcccrcrc}
\toprule
& \multicolumn{2}{c}{Blind teacher} & & \multicolumn{2}{c}{Student $-$ base} & \multicolumn{2}{c}{$\lambda = 0.75$ $-$ student} \\
\cmidrule(lr){2-3}\cmidrule(lr){5-6}\cmidrule(l){7-8}
Benchmark & Accuracy & Chance & Img / txt & Difference & $p$ & Difference & $p$ \\
\midrule
MathVista & 20.33 & 17.67 & 239 / 61 & $-14.19$ & 0.09 & $+4.71$ & 0.56 \\
MMStar & 19.67 & 25.00 & 241 / 59 & $-18.92$ & 0.004 & $-3.01$ & 0.74 \\
LogicVista & 32.33 & 23.21 & 203 / 97 & $+1.35$ & 0.92 & $+1.07$ & 0.91 \\
WeMath & 30.67 & 22.23 & 208 / 92 & $+3.14$ & 0.73 & $-7.02$ & 0.32 \\
\bottomrule
\end{tabular}
\end{table}

\paragraph{Relabeling with a larger budget.} The blind teacher answers from a plain
prompt, greedily, with at most 1{,}024 new tokens, well below the length of its own
traces (Table~\ref{tab:config}). Rerun with these settings, 274 to 280 of the 300
answers on each benchmark's questions 0--299 reach that budget, so an image-requiring item is, in practice,
one the teacher did not answer correctly within it. We therefore relabel every item
with the teacher's own chat template, thinking enabled, and 8{,}192 tokens, where at
most 34 answers per benchmark reach the budget. Between 18\% and 30\% of items change
stratum (Table~\ref{tab:relabel}). The MathVista result is unchanged: the cost stays
on image-requiring items and $\lambda = 0.75$ recovers it there. On LogicVista the
same hedging appears as on MMStar, a resolvable cost on image-requiring items offset
on text-solvable ones. On MMStar the cost on image-requiring items remains resolvable,
but the difference between strata becomes marginal. We chose this setting in advance
because it is how the teacher reasons when it writes the distillation traces. Two
further settings bracket it: the original settings rerun (greedy decoding reproduces
85--92\% of the original labels, since batching changes the arithmetic) and the chat
template without thinking at 4{,}096 tokens. Under the latter the MMStar cost on
image-requiring items is not resolvable ($-4.25$ \ci{-9.27}{+0.77}) and LogicVista shows
no hedging (between strata $p = 0.65$). Only the MathVista result holds under all four
labelings: a resolvable cost on image-requiring items ($-12.55$ to $-13.43$), none on
text-solvable ones, and a resolvable recovery by $\lambda = 0.75$ there ($+8.44$ to
$+11.64$); the difference between its strata is never resolvable ($p$ from 0.09 to 0.14).

\begin{table}[h]
\centering
\caption{Blind-teacher strata before and after relabeling (teacher's chat template,
thinking enabled, 8{,}192 tokens), questions 0--299 of each benchmark. Changed: items
that move between strata. $p$: permutation test of the difference between strata.
$\star$: interval excludes zero.}
\label{tab:relabel}
\scriptsize
\setlength{\tabcolsep}{2.5pt}
\begin{tabular}{lcccccc}
\toprule
& Img / txt & & \multicolumn{2}{c}{Student $-$ base, image-requiring} & $p$ & $\lambda = 0.75$ $-$ student, \\
\cmidrule(lr){4-5}
Benchmark & (relabeled) & Changed & before & after & before $\to$ after & image-req.\ (after) \\
\midrule
MathVista & 189 / 111 & 80 & $-12.55^{\star}$ & $-13.23$ \ci{-20.63}{-5.29}$^{\star}$ & $0.09 \to 0.14$ & $+11.64$ \ci{+4.23}{+19.05}$^{\star}$ \\
MMStar & 236 / 64 & 53 & $-7.05^{\star}$ & $-5.93$ \ci{-11.86}{-0.42}$^{\star}$ & $0.004 \to 0.05$ & $+3.81$ \ci{-1.69}{+9.32} \\
LogicVista & 193 / 107 & 90 & $-6.90$ & $-15.03$ \ci{-22.80}{-7.25}$^{\star}$ & $0.92 \to 0.002$ & $+9.33$ \ci{+1.55}{+17.10}$^{\star}$ \\
WeMath & 173 / 127 & 87 & $+0.96$ & $-0.58$ \ci{-9.25}{+8.09} & $0.73 \to 0.91$ & $+4.62$ \ci{-2.89}{+12.14} \\
\bottomrule
\end{tabular}
\end{table}

\paragraph{Relabeling with three independent models.} The labels of the main text
come from the teacher itself. To test whether the result depends on this one teacher,
we relabel with three independent models: GPT-4o, Gemini-2.5-Flash, and GPT-5. Each
answers every question without the image, with a budget of 8{,}192 tokens (4{,}096
for GPT-4o); an item that at least two of the three answer wrong is image-requiring.

\begin{table}[h]
\centering
\caption{Strata from independent models, questions 0--299. $\star$: interval excludes zero.}
\label{tab:indep}
\scriptsize
\setlength{\tabcolsep}{3pt}
\begin{tabular}{llcccc}
\toprule
& & Img / txt & \multicolumn{2}{c}{Student $-$ base} & $\lambda = 0.75$ $-$ student \\
\cmidrule(lr){4-5}
Benchmark & Labels & items & image-requiring & text-solvable & image-requiring \\
\midrule
MathVista & Majority of three & 189 / 111 & $-14.29^{\star}$ & $-1.80$ & $+9.52^{\star}$ \\
 & GPT-4o only & 204 / 96 & $-14.22^{\star}$ & $0.00$ & $+8.33^{\star}$ \\
 & Gemini-2.5-Flash only & 190 / 110 & $-10.00^{\star}$ & $-9.09$ & $+8.95^{\star}$ \\
 & GPT-5 only & 182 / 118 & $-15.38^{\star}$ & $-0.85$ & $+8.24^{\star}$ \\
LogicVista & Majority of three & 219 / 81 & $-12.79^{\star}$ & $+7.41$ & $+9.59^{\star}$ \\
 & GPT-4o only & 219 / 81 & $-11.87^{\star}$ & $+4.94$ & $+9.59^{\star}$ \\
 & Gemini-2.5-Flash only & 203 / 97 & $-12.81^{\star}$ & $+4.12$ & $+6.40$ \\
 & GPT-5 only & 189 / 111 & $-12.17^{\star}$ & $+0.90$ & $+10.05^{\star}$ \\
\bottomrule
\end{tabular}
\end{table}

\emph{The result does not depend on which model labels the items.} Under all eight
labelings the student is resolvably below the base on image-requiring items and shows
no resolvable loss on text-solvable ones; under seven of them interpolation resolvably
recovers the image-requiring stratum. The majority labels disagree with the teacher's
on 27--30\% of items, and the result is unchanged.

\emph{Reasoning failure and truncation cannot create this gap.} A text-solvable item
that is put in the image-requiring stratum because of a reasoning failure only dilutes
the gap between strata. GPT-5, the strongest reasoner of the three, gives the clearest
gap: $-15.38$ on image-requiring MathVista items against $-0.85$ on text-solvable ones.
Truncation is also nearly absent: of the 300 MathVista answers, GPT-5 truncates none,
GPT-4o one, and Gemini ten; on LogicVista the counts are 0, 0, and 2.

\FloatBarrier
\section{Where the Cost Is}
\label{app:cost}

\subsection{Budget Sweep}
\label{app:budget}

\S\ref{sec:inert} varies the student's generation budget on MathVista from 64 to
1{,}536 tokens, forcing a conclusion at each (Table~\ref{tab:budget_mv}). The last
column compares the student at each budget with the base on image-requiring
items. The base is evaluated once, at 1{,}536 tokens; its answers are short, and 3
of its 300 MathVista responses reach the budget.

\begin{figure}[h]
\centering
\begin{subfigure}{0.48\textwidth}
\includegraphics[width=\textwidth]{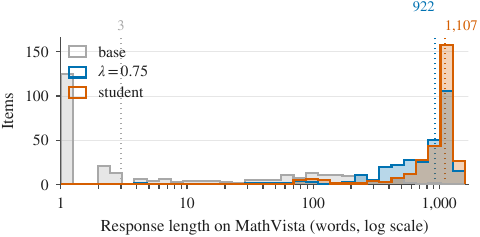}
\caption{Response length.}
\label{fig:lengths}
\end{subfigure}\hfill
\begin{subfigure}{0.48\textwidth}
\includegraphics[width=\textwidth]{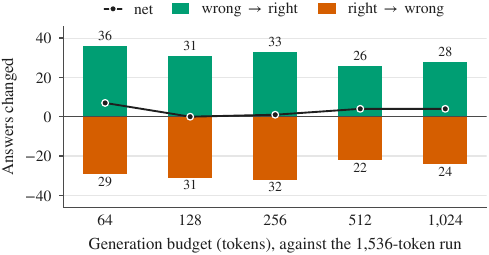}
\caption{Answers that change with the budget.}
\label{fig:churn}
\end{subfigure}
\caption{The reasoning habit, and what it does to answers. \textbf{(a)} On
MathVista the base answers in a median of 3 words, the student writes 1{,}107,
and $\lambda = 0.75$ writes 922 (\S\ref{sec:behavior}). \textbf{(b)} Against the
1{,}536-token run, each smaller budget turns between 26 and 36 of the student's
answers from wrong to right and between 22 and 32 from right to wrong. The
accuracy moves by at most 2.33 points while the individual answers do not hold
still (\S\ref{sec:inert}).}
\end{figure}

The cost on image-requiring items is resolvable at every budget, between $-10.04$
and $-12.55$ points: shortening the student's responses tenfold does not remove
it. Between the 64- and 1{,}536-token levels only sixty percent of the questions keep
the same answer: 36 turn right and 29 turn wrong. Figures~\ref{fig:lengths} and~\ref{fig:churn} plot the response lengths and the
answers that change with the budget.

\begin{table}[h]
\centering
\caption{MathVista, student at six generation budgets ($n = 300$; 239
image-requiring items). $\Delta$ is item-paired against the 1{,}536-token run.
Last column: student minus base on image-requiring items. $\star$: interval
excludes zero.}
\label{tab:budget_mv}
\scriptsize
\setlength{\tabcolsep}{3pt}
\begin{tabular}{rccccc}
\toprule
Budget & Acc. & Median words & $\Delta$ vs.\ 1{,}536 & Turned right / wrong & Cost, image-requiring \\
\midrule
64 & 55.00 & 106 & $+2.33$ \ci{-3.00}{+7.33} & 36 / 29 & $-10.04$ \ci{-16.32}{-3.77}$^{\star}$ \\
128 & 52.67 & 154 & $+0.00$ \ci{-5.00}{+5.33} & 31 / 31 & $-11.72$ \ci{-17.99}{-5.44}$^{\star}$ \\
256 & 53.00 & 251 & $+0.33$ \ci{-4.67}{+5.67} & 33 / 32 & $-10.88$ \ci{-17.57}{-4.18}$^{\star}$ \\
512 & 54.00 & 439 & $+1.33$ \ci{-3.33}{+5.67} & 26 / 22 & $-11.30$ \ci{-17.57}{-5.02}$^{\star}$ \\
1{,}024 & 54.00 & 787 & $+1.33$ \ci{-3.33}{+6.00} & 28 / 24 & $-11.72$ \ci{-18.41}{-5.44}$^{\star}$ \\
1{,}536 & 52.67 & 1{,}107 & --- & --- & $-12.55$ (Figure~\ref{fig:strata}) \\
\bottomrule
\end{tabular}
\end{table}

\subsection{Copying the Template}
\label{app:template}

We truncated the teacher's traces at three different lengths and trained one student on each; the truncated traces stop in the middle of a sentence, with no closing tag and no answer (Table~\ref{tab:truncation}). The base never opens \texttt{<think>}, its median response is 3 words, and it is the row with the highest accuracy in the table. The four distilled students open \texttt{<think>} in all 300 responses; the opening format is copied one hundred percent. After that they part ways: with the teacher's traces cut at 512 tokens, the student closes the tag in only 4 responses and gives a \verb|\boxed{}| answer in none, with accuracy 22.00\%; cut at 2048, 296 give an answer, almost the same as the 297 with no truncation at all. The cutting of the teacher's traces was originally an accident of the training budget, yet the student took the cut as part of the format.

\begin{table}[h]
\centering
\caption{Students trained on teacher traces truncated at different lengths
(MathVista, 300 questions).}
\label{tab:truncation}
\scriptsize
\setlength{\tabcolsep}{3pt}
\begin{tabular}{lccccc}
\toprule
Model & Median words & Accuracy & Opens \texttt{<think>} & Closes \texttt{</think>} & Gives \verb|\boxed{}| \\
\midrule
Base & 3 & 62.33 & 0 & 0 & 19 \\
Truncated at 512 & 343 & 22.00 & 300 & 4 & 0 \\
Truncated at 1024 & 764 & 36.00 & 300 & 43 & 28 \\
Truncated at 2048 & 1,170 & 53.33 & 300 & 133 & 296 \\
Not truncated (our student) & 1,107 & 52.67 & 300 & 134 & 297 \\
\bottomrule
\end{tabular}
\end{table}

\subsection{Two Items from the Damage Set}
\label{app:damage}

\begin{figure}[h]
\centering
\includegraphics[width=\textwidth]{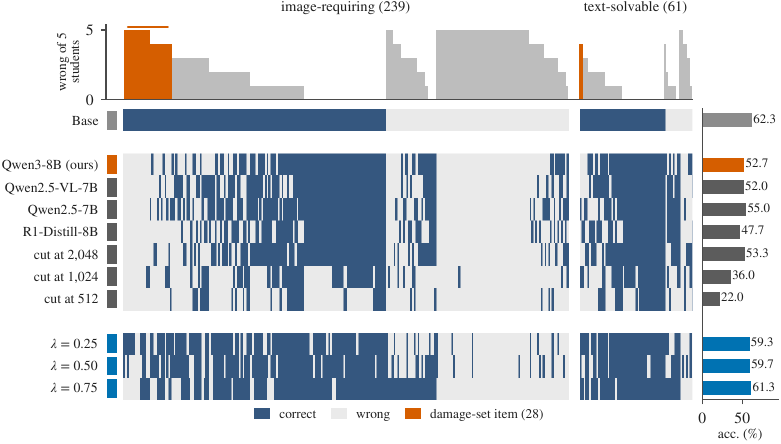}
\caption{Every MathVista item (columns) for every model (rows); dark cells are
correct answers. Columns are split into image-requiring and text-solvable items.
Within each block, items the base answers correctly come first, ordered by how many
of the five students that define the damage set get them wrong (top bars; these
five are all students except the two whose teacher traces were cut at 512 and
1{,}024 tokens), followed by items the base gets wrong. The 28 damage-set items
(vermilion; 26 image-requiring, 2 text-solvable) sit at the left edge: the base
answers every one, the students fail most of them, and the interpolated models
answer more of them the closer they are to the base (71\%, 50\% and 46\% at
$\lambda = 0.25$, 0.50 and 0.75). Right: accuracy of each row.}
\label{fig:items}
\end{figure}

\begin{figure}[h]
\centering
\scriptsize
\setlength{\tabcolsep}{0pt}
\begin{tabular}{@{}p{20mm}@{\hspace{3mm}}p{108mm}@{}}
\includegraphics[width=20mm]{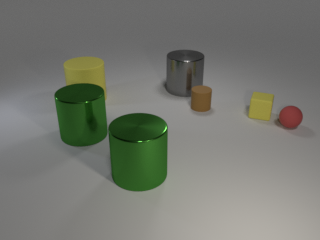} &
\begin{minipage}[t]{108mm}\vspace{0pt}
\emph{Subtract all yellow matte blocks. Subtract all tiny brown cylinders. How many
objects are left?}~(gold: \textbf{5})\\[1.2mm]
base\hspace{4mm}\textbf{5}~$\checkmark$\hfill 1 word\\[.6mm]
student\hspace{1.5mm}Okay, let's see. The question is asking me to subtract all
yellow matte blocks and all tiny brown cylinders \ldots\ This results in
\textbf{three objects} remaining.~$\boxed{3}$~$\times$\hfill \textbf{913 words}
\end{minipage}\\[3mm]
\includegraphics[width=20mm]{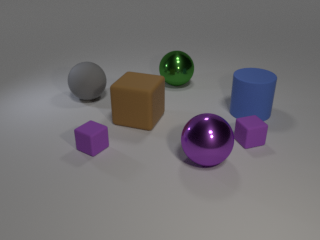} &
\begin{minipage}[t]{108mm}\vspace{0pt}
\emph{Subtract all big red metallic spheres. Subtract all big brown matte things.
How many objects are left?}~(gold: \textbf{6})\\[1.2mm]
base\hspace{4mm}\textbf{6}~$\checkmark$\hfill 1 word\\[.6mm]
student\hspace{1.5mm}Okay, let's see. The question is asking me to subtract all the
big red metallic spheres \ldots\ \textcolor{gray}{Wait, I have spent enough time.
The final answer is}~$\boxed{5}$? Wait, but how can I be sure? Let me try to
think again. \ldots\ Then subtracting all big~$\times$\hfill \textbf{1{,}277 words}
\end{minipage}
\end{tabular}
\caption{Two of the 28 MathVista items that at least four of the five
independently trained students answer wrong while the base answers them
correctly (\S\ref{sec:damage}). Both are counting questions the base settles in
one word. The student reasons for about a thousand words and settles on the wrong
count. In the second item the student reaches the budget; the forced conclusion
(\S\ref{sec:truncation}; cue in grey) yields 5, and the student starts doubting it
before its 64 tokens run out. Text is verbatim, elided at \ldots}
\label{fig:qualitative}
\end{figure}

Figure~\ref{fig:items} places every MathVista item for every model, and
Figure~\ref{fig:qualitative} shows two items of the damage set of
\S\ref{sec:damage} with the base's and the student's answers verbatim.

\subsection{Eight Explanations, Each Excluded}
\label{app:excluded}

Table~\ref{tab:excluded} lists the eight explanations of \S\ref{sec:damage} and
the evidence against each. The paragraphs below describe the three tests not
reported elsewhere; parameter drift and position effects follow in
Appendices~\ref{app:drift} and~\ref{app:position}.

\begin{table}[h]
\centering
\caption{Eight explanations for the perception cost, each tested against one
direct measurement and not supported by it (\S\ref{sec:damage}).}
\label{tab:excluded}
\footnotesize
\begin{tabular}{p{4.0cm}p{9.1cm}}
\toprule
Explanation & Evidence against \\
\midrule
The training data contain no images & A student trained on 997 examples that all carry an image loses 7.05 points on image-requiring MMStar items ($[-13.69, -0.41]$), the same net loss of 17 items as the text-only student \\
The backbone reverts toward the text model & The cold start moves the language backbone by 0.0348, and its distance to the text model stays at 0.38 (0.3804 $\to$ 0.3812; Appendix~\ref{app:drift}) \\
The vision encoder is damaged & None of its 390 parameter tensors changes, in the student or in any RL checkpoint; 433 of the 434 language tensors do \\
Attention to the image fades with generated length & The pooled rise of hallucination with position (4.56\% to 15.87\%) mostly disappears within groups of equal response length; image dependence fades by 74 to 87\% from the first to the last position band in all five models measured, base included (Appendix~\ref{app:position}) \\
Long reasoning traces cause it & Across ten models, response length and the cost on image-requiring items show no resolvable relation ($\rho = -0.127$; Appendix~\ref{sec:dissoc}) \\
The model stops attending to the image & The share of attention on image tokens rises from 4.81\% to 5.05\% (36 layers, 200 items) \\
The model depends less on the image & Deleting the image moves the student's token distributions more than the base's (mean KL $0.566 \to 0.686$, log-probability drop $0.608 \to 0.733$; 1{,}004 AMBER images, both intervals excluding zero) \\
The teacher's lack of visual training transfers & The student of a visually trained teacher loses 12.97 points on image-requiring MathVista items, more than the 7.95 lost by the student of its text-only counterpart (Appendix~\ref{sec:dissoc}) \\
\bottomrule
\end{tabular}
\end{table}

\paragraph{Images in the training data.} We built a second cold-start set in which
every example carries an image: the student answered Geometry3K questions, and 997
answers that were correct and followed the teacher's structure were kept. A model
trained on this set from the base never receives a text-only gradient. On
image-requiring MMStar items it loses 7.05 points ($[-13.69, -0.41]$), the same
net loss of 17 items as the text-only student, reached through different items:
the two disagree on 72 of the 241. Its MathVista accuracy is 28.67, so the set
fails as a recipe and serves only as a control.

\begin{figure}[h]
\centering
\includegraphics[width=\textwidth]{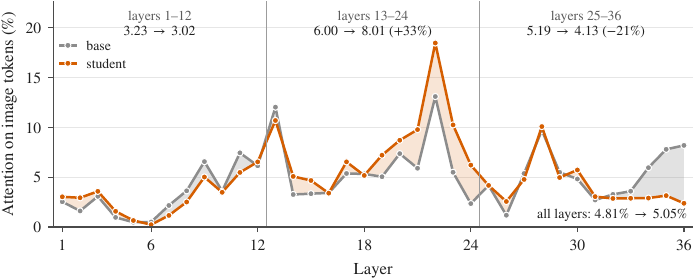}
\caption{Share of attention that generated tokens place on image tokens, layer by
layer, over 200 items. The student attends to the image more than the base in the
middle layers and less in the last ones; over all layers the share rises from
4.81\% to 5.05\%.}
\label{fig:attn_layers}
\end{figure}

\paragraph{Attention to image tokens.} Forward hooks on all 36 layers record the
share of attention that generated tokens place on image tokens, over 200 items.
The share rises from 4.81\% in the base to 5.05\% in the student. It moves between
depths: up 33\% in the middle third of the layers, down 21\% in the last third
(Figure~\ref{fig:attn_layers}).

\paragraph{Deleting the image.} Attention is correlational, so we also test
dependence causally. Each model describes each AMBER image (the first 128
generated tokens); we then score that same text with and without the image and
measure how far the next-token distributions move (mean KL divergence) and how
much the log-probability of the generated tokens drops. Both move more for the
student than for the base: KL $0.566 \to 0.686$ (difference $[+0.11, +0.13]$) and
log-probability drop $0.608 \to 0.733$ (difference $[+0.112, +0.137]$), paired over
1{,}004 images. The difference is positive in each of four position bands (tokens
0--24, 25--49, 50--99, 100--127). The student uses the image more, not less.

\subsection{Parameter Drift}
\label{app:drift}

We compare the 434 language-backbone parameter tensors that Qwen2.5-3B,
Qwen2.5-3B-Instruct, Qwen2.5-VL-3B-Instruct and the student share, with the same
names and shapes. For each tensor we take the relative distance
$\lVert B - A\rVert_F / \lVert A \rVert_F$ and report the median over tensors
(Table~\ref{tab:drift_table}).

\begin{table}[h]
\centering
\caption{How far each training step moves the language backbone: median relative
distance over the 434 shared parameter tensors.}
\label{tab:drift_table}
\footnotesize
\begin{tabular}{llc}
\toprule
Step & From $\to$ to & Median distance \\
\midrule
Instruction tuning & Qwen2.5-3B $\to$ Qwen2.5-3B-Instruct & 0.0108 \\
Multimodal alignment & Qwen2.5-3B-Instruct $\to$ Qwen2.5-VL-3B-Instruct & 0.3804 \\
Cold start (ours) & Qwen2.5-VL-3B-Instruct $\to$ student & 0.0348 \\
RL (ours, 3 seeds) & student $\to$ RL checkpoint & 0.0017 / 0.0017 / 0.0017 \\
\midrule
\multicolumn{2}{l}{Distance to the text model (Qwen2.5-3B-Instruct): base / student} & 0.3804 / 0.3812 \\
\bottomrule
\end{tabular}
\end{table}

\begin{figure}[h]
\centering
\includegraphics[width=\textwidth]{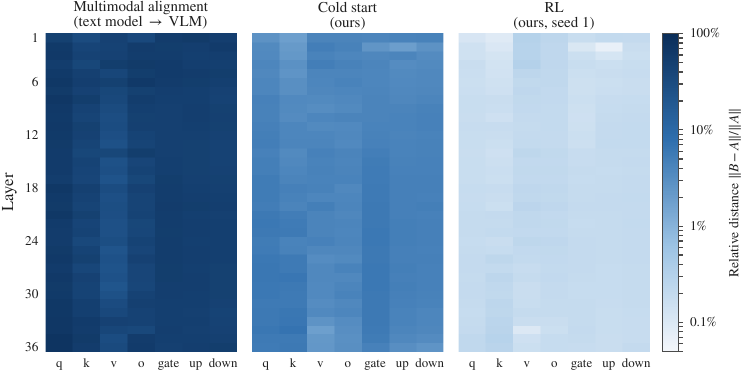}
\caption{How far each training step moves each weight matrix of the language
backbone, layer by layer (relative distance, log color scale; q, k, v, o: attention
projections; gate, up, down: MLP). Multimodal alignment moves every matrix by 22 to
79\%; the cold start moves each by 1.8 to 6.8\%; RL moves each by less than a third
of a percent. Medians over all 434 tensors are in Table~\ref{tab:drift_table}.}
\label{fig:drift_layers}
\end{figure}

Multimodal alignment moved the backbone 35 times as far as instruction tuning.
The cold start moves it 3.5\%, under a tenth of that alignment step, and does not
move it back toward the text model: the distance to Qwen2.5-3B-Instruct stays at
0.38. Per tensor, the RL step has a median norm 4.0\% of the cold-start update's (the
ratio of the two relative drifts in Table~\ref{tab:drift_table}, 0.0017 to 0.0348,
is 4.9\%) and is orthogonal to it (median cosine over tensors $-0.0004$). During the cold start 433 of the 434
language tensors change, and none of the 390 vision-tower tensors do; the same
holds for all three RL checkpoints, whose prompts contain no images.
Figure~\ref{fig:drift_layers} breaks the distance down by layer and weight matrix.

\subsection{Position Effects}
\label{app:position}

Token position is a strong free signal for hallucinated object words, about as
strong as the image-contrast signals (Appendix~\ref{app:audit}), and it is tempting to read this as grounding fading
with distance from the image. The data do not support that reading.

\paragraph{Pooled rates mix response lengths.} On Qwen2.5-VL-3B the hallucination
rate of object words rises with absolute token position: 4.56\% at positions
0--39, 5.72\% at 40--79, 9.45\% at 80--119, 15.87\% at 120--159. High positions exist
only in long responses, and long responses hallucinate more throughout. Grouping
responses by their number of object words removes most of the rise
(Table~\ref{tab:position_strat}). Within each group the trend is flat or
non-monotonic, and the group of long responses is highest at the earliest
positions, the opposite of what fading grounding predicts.

\begin{table}[h]
\centering
\caption{Hallucination rate of object words by absolute token position, grouped by
the response's number of object words (Qwen2.5-VL-3B, AMBER).}
\label{tab:position_strat}
\footnotesize
\begin{tabular}{lccc}
\toprule
Position & Short ($\leq 7$) & Medium (8--12) & Long ($\geq 13$) \\
\midrule
0--19 & 4.46\% & 4.52\% & 7.83\% \\
20--39 & 4.97\% & 3.77\% & 3.85\% \\
40--59 & 5.96\% & 4.51\% & 6.52\% \\
\bottomrule
\end{tabular}
\end{table}

\paragraph{Within a response.} Splitting each response's object words into a first
and a second half, the second half hallucinates more in three of four models; on
Qwen2.5-VL-7B the interval contains zero (Table~\ref{tab:position_within}).

\begin{table}[h]
\centering
\caption{Hallucination rate in the first and second half of each response's object
words, averaged over responses with at least two object words (with an odd count,
the middle word goes to the second half). Paired over responses.}
\label{tab:position_within}
\footnotesize
\begin{tabular}{lcccc}
\toprule
Model & Responses & First half & Second half & Difference \\
\midrule
Qwen2.5-VL-3B & 1{,}002 & 4.94 & 6.75 & $+1.80$ \ci{+0.80}{+2.77} \\
Qwen2.5-VL-7B & 1{,}000 & 5.11 & 5.84 & $+0.73$ \ci{-0.18}{+1.71} \\
LLaVA-1.5-7B & 998 & 4.50 & 8.56 & $+4.06$ \ci{+3.10}{+5.00} \\
SmolVLM & 986 & 4.81 & 6.09 & $+1.28$ \ci{+0.23}{+2.33} \\
\bottomrule
\end{tabular}
\end{table}

\paragraph{Image dependence fades in every model.} Per-token image dependence, the
KL divergence between the next-token distributions with and without the image,
falls from the first position band (tokens 0--24) to the last (100--127) by 80\% in
Qwen2.5-VL-3B, 82\% in Qwen2.5-VL-7B, 87\% in LLaVA-1.5-7B, 74\% in SmolVLM, and
78\% in the student. The fade is a property of these models that distillation
leaves in place, not a change it introduces.

\subsection{The Ten Models Behind \S\ref{sec:damage}}
\label{sec:dissoc}

\begin{figure}[h]
\centering
\includegraphics[width=0.5\textwidth]{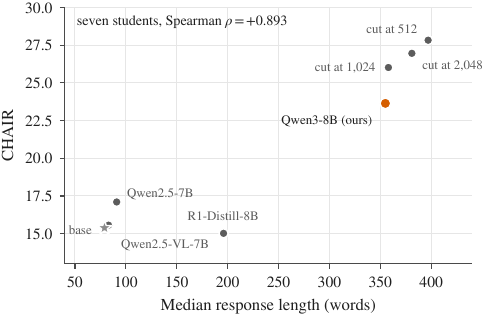}
\caption{AMBER median response length against CHAIR for the seven students of
Table~\ref{tab:models} ($\rho = +0.893$).}
\label{fig:verbosity}
\end{figure}

\S\ref{sec:damage} separates the perception cost from hallucination using the ten
models of Table~\ref{tab:models}: seven students trained under different teachers or
trace caps, and the three interpolated models of \S\ref{sec:scalar}. Across the ten,
response length and the cost on image-requiring items show no resolvable relation
(Spearman $\rho = -0.127$, permutation $p = 0.73$). Across the seven students,
response length and CHAIR on AMBER rise together ($\rho = +0.893$;
Figure~\ref{fig:verbosity}).

The 512-token cap cuts many of the long-writing students' AMBER descriptions
(Table~\ref{tab:config}), which undercounts their hallucination, since the cut
tails hallucinate most. On the 607 images where neither the base nor the student
reaches the cap, the student's excess CHAIR is $+5.96$ \ci{+4.46}{+7.43}, against
$+8.26$ on all images; this subset in turn favors the student's shorter descriptions,
so neither number is unbiased, and both are resolvable.

\subsection{The RL Stage}
\label{app:rl}
\label{app:seeds}

\S\ref{sec:capability} runs the RL stage from the student with three seeds. On
MathVista, seed 1 scores 53.00 after forcing, against the student's 52.67. On the
114 free-form MathVision items the seeds score 26.32, 24.56 and 21.05, against
15.79 for the base, 20.18 for the student and 20.18 for $\lambda = 0.75$. Averaged
over seeds, the RL checkpoint is 8.19 points above the base
($[+1.75, +14.62]$), 3.80 above the student ($[-3.22, +10.53]$) and 3.80 above
$\lambda = 0.75$ ($[-1.75, +9.36]$). Seed by seed, the differences from the base
are $+10.53$, $+8.77$ and $+5.26$; the first two intervals exclude zero.
Table~\ref{tab:rl} gives seed 1 on the four benchmarks evaluated after RL: against
the base, the only resolvable gain is on MathVision; against the student, RL also
recovers LogicVista ($+7.00$).

\begin{table}[h]
\centering
\caption{The RL stage against the base and the student, item-paired. MMStar was not
evaluated after RL. $^\dagger$The 114 free-form items. $\star$: interval excludes zero.}
\label{tab:rl}
\scriptsize
\setlength{\tabcolsep}{3pt}
\begin{tabular}{lcccccc}
\toprule
Benchmark & Seed & Base & Student & RL & RL $-$ base & RL $-$ student \\
\midrule
MathVista & 1 & 62.33 & 52.67 & 53.00 & $-9.33$ \ci{-15.00}{-3.33}$^{\star}$ & $+0.33$ \ci{-4.67}{+5.33} \\
LogicVista & 1 & 42.67 & 35.33 & 42.33 & $-0.33$ \ci{-7.67}{+6.67} & $+7.00$ \ci{+1.33}{+12.67}$^{\star}$ \\
WeMath & 1 & 52.00 & 52.00 & 54.00 & $+2.00$ \ci{-4.00}{+7.67} & $+2.00$ \ci{-3.33}{+7.33} \\
MathVision$^\dagger$ & 1 & 15.79 & 20.18 & 26.32 & $+10.53$ \ci{+2.63}{+18.42}$^{\star}$ & $+6.14$ \ci{-1.75}{+14.04} \\
MathVision$^\dagger$ & 2 & 15.79 & 20.18 & 24.56 & $+8.77$ \ci{+0.88}{+16.67}$^{\star}$ & $+4.39$ \ci{-4.39}{+13.16} \\
MathVision$^\dagger$ & 3 & 15.79 & 20.18 & 21.05 & $+5.26$ \ci{-1.75}{+11.40} & $+0.88$ \ci{-7.02}{+8.77} \\
\bottomrule
\end{tabular}
\end{table}

\FloatBarrier
\section{Levers One and Two}
\label{app:levers12}

\subsection{Forcing a Conclusion}
\label{app:forcing}

Against the unforced run at 2{,}048 tokens, forcing at 1{,}536 turns 55 MathVista
questions right and 25 wrong (net $+30$, $+10.00$ points). Of the 55, 16 had no
extractable answer before; the other 39, and all 25 that turned wrong, had an
answer, which changed when the response was cut at 1{,}536 tokens and forced to
conclude. At 1{,}536 tokens, 226 of the student's 300 responses reach the budget
and are forced; the other 74 end on their own, each with an answer. Forcing also
raises accuracy on the image-requiring items by $+10.46$ \ci{+4.18}{+16.74}: the
perception cost of \S\ref{sec:strata} is measured with forcing on. On the RL
checkpoint, forcing is worth $+9.33$ \ci{+4.00}{+14.67}.

\subsection{Truncating Responses}
\label{app:truncate}

\S\ref{sec:verbosity} cuts each model's own AMBER descriptions to their first 50,
100 and 200 words and rescores them. CHAIR rises with the number of words kept in
all six models, from four families (Table~\ref{tab:sixmodels}). The steepest rise
belongs to a model we did not train: InternVL2.5-8B goes from 9.93 at 50 words to
24.34 in full.

\begin{table}[h]
\centering
\caption{CHAIR after truncating each model's AMBER descriptions to their first $K$
words (all 1{,}004 images).}
\label{tab:sixmodels}
\footnotesize
\begin{tabular}{lccccc}
\toprule
Model & $K = 50$ & $K = 100$ & $K = 200$ & Full & Median words \\
\midrule
Qwen2.5-VL-3B (base) & 10.51 & 13.46 & 15.26 & 15.38 & 79 \\
Student & 12.28 & 16.98 & 21.72 & 23.64 & 355 \\
Qwen2.5-VL-7B & 10.18 & 12.10 & 12.27 & 12.27 & 84 \\
LLaVA-1.5-7B & 13.29 & 17.00 & 17.01 & 17.01 & 66 \\
SmolVLM & 11.30 & 14.41 & 19.41 & 22.50 & 300 \\
InternVL2.5-8B & 9.93 & 14.45 & 20.12 & 24.34 & 382 \\
\bottomrule
\end{tabular}
\end{table}

The same cut separates the two teachers of \S\ref{sec:verbosity} that differ only
in visual training (Table~\ref{tab:twoteacher}). Their students differ by 1.54
CHAIR points in full. Cut to the same length with the student's own tokenizer,
the gap is not resolvable up to 110 tokens and returns from 160 on. The median
responses are 106 and 96 tokens long.

\begin{table}[h]
\centering
\caption{CHAIR of the text-only teacher's student (Qwen2.5-7B) minus that of the
visually trained teacher's student (Qwen2.5-VL-7B), after cutting both students'
AMBER descriptions to their first $K$ tokens. Paired over 1{,}004 images.
$\star$: interval excludes zero.}
\label{tab:twoteacher}
\scriptsize
\setlength{\tabcolsep}{2.5pt}
\begin{tabular}{lcccccc}
\toprule
$K$ (tokens) & 50 & 80 & 110 & 160 & 256 & Full \\
\midrule
Difference & $+0.21$ & $+0.33$ & $+0.80$ & $+1.44^{\star}$ & $+1.52^{\star}$ & $+1.54^{\star}$ \\
95\% CI & \ci{-0.87}{+1.31} & \ci{-0.72}{+1.39} & \ci{-0.28}{+1.86} & \ci{+0.32}{+2.49} & \ci{+0.42}{+2.60} & \ci{+0.44}{+2.62} \\
\bottomrule
\end{tabular}
\end{table}

\FloatBarrier
\section{Lever Three}
\label{app:bpi}

\begin{figure}[h]
\centering
\includegraphics[width=\textwidth]{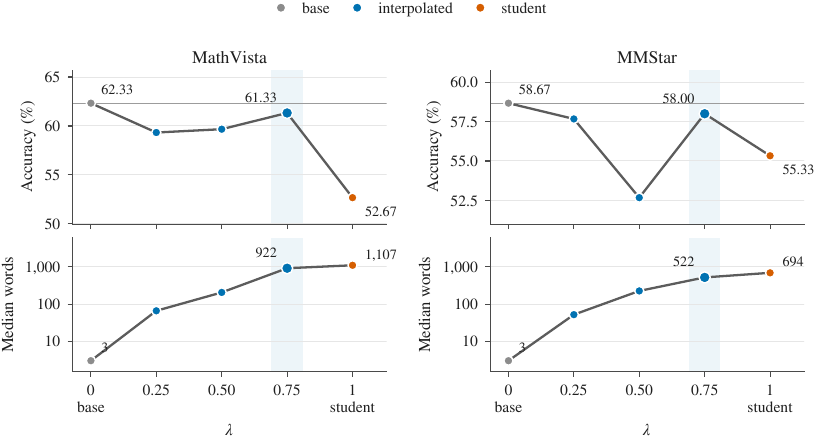}
\caption{The interpolation line from the base ($\lambda = 0$) to the student
($\lambda = 1$). Left axis: accuracy. Right axis: median response length, log
scale. On MathVista every interpolated model is more accurate than the student, already
at $\lambda = 0.25$, while response length approaches the student's only at
$\lambda = 0.75$ (\S\ref{sec:lambda_family}). Numbers and intervals in
Table~\ref{tab:lambda}.}
\label{fig:lambda}
\end{figure}

Figure~\ref{fig:lambda} and Table~\ref{tab:lambda} give the full interpolation
line on MathVista and MMStar; Table~\ref{tab:lambda5} gives $\lambda = 0.75$ on all
five accuracy benchmarks; Table~\ref{tab:lambda_strata} splits the result by
blind-teacher stratum.

\begin{table}[h]
\centering
\caption{The full interpolation sweep on MathVista and MMStar ($n = 300$ each),
item-paired differences. Same budget, forcing and extractor as
Table~\ref{tab:verdict}; the $\lambda = 0.75$ row shares its resamples with
Tables~\ref{tab:verdict} and~\ref{tab:lambda5}. $\star$: interval excludes zero.}
\label{tab:lambda}
\scriptsize
\setlength{\tabcolsep}{1.5pt}
\begin{tabular}{lcllcll}
\toprule
& \multicolumn{3}{c}{MathVista} & \multicolumn{3}{c}{MMStar} \\
\cmidrule(r){2-4}\cmidrule(l){5-7}
$\lambda$ & Acc. & $-$ Base & $-$ Student & Acc. & $-$ Base & $-$ Student \\[-1pt]
\midrule
0 (base) & 62.33 & --- & $+9.67$ \ci{+3.67}{+15.67}$^{\star}$ & 58.67 & --- & $+3.33$ \ci{-2.00}{+8.33} \\
0.25 & 59.33 & $-3.00$ \ci{-7.33}{+1.33} & $+6.67$ \ci{+0.67}{+12.67}$^{\star}$ & 57.67 & $-1.00$ \ci{-5.00}{+3.00} & $+2.33$ \ci{-3.33}{+7.67} \\
0.50 & 59.67 & $-2.67$ \ci{-8.33}{+2.67} & $+7.00$ \ci{+1.33}{+13.00}$^{\star}$ & 52.67 & $-6.00$ \ci{-11.67}{-0.33}$^{\star}$ & $-2.67$ \ci{-8.67}{+3.00} \\
\textbf{0.75} & \textbf{61.33} & $-1.00$ \ci{-6.33}{+4.67} & $\mathbf{+8.67}$ \ci{+3.00}{+14.33}$^{\star}$ & \textbf{58.00} & $-0.67$ \ci{-6.00}{+5.00} & $+2.67$ \ci{-2.33}{+8.00} \\
1 (student) & 52.67 & $-9.67$ \ci{-15.67}{-3.67}$^{\star}$ & --- & 55.33 & $-3.33$ \ci{-8.33}{+2.00} & --- \\
\bottomrule
\end{tabular}
\end{table}

\begin{table}[h]
\centering
\caption{$\lambda = 0.75$ on all five accuracy benchmarks, item-paired against the
student and the base. Last column: the median response length of $\lambda = 0.75$
as a share of the student's. $\star$: interval excludes zero.}
\label{tab:lambda5}
\scriptsize
\setlength{\tabcolsep}{3pt}
\begin{tabular}{lccclll}
\toprule
Benchmark & Base & Student & $\lambda=0.75$ & $\lambda$ $-$ Student & $\lambda$ $-$ Base & Length kept \\
\midrule
MathVista & 62.33 & 52.67 & 61.33 & $+8.67$ \ci{+3.00}{+14.33}$^{\star}$ & $-1.00$ \ci{-6.33}{+4.67} & 83\% \\
MMStar & 58.67 & 55.33 & 58.00 & $+2.67$ \ci{-2.33}{+8.00} & $-0.67$ \ci{-6.00}{+5.00} & 75\% \\
LogicVista & 42.67 & 35.33 & 45.33 & $+10.00$ \ci{+4.00}{+16.00}$^{\star}$ & $+2.67$ \ci{-4.00}{+9.67} & 96\% \\
WeMath & 52.00 & 52.00 & 58.00 & $+6.00$ \ci{+0.67}{+11.67}$^{\star}$ & $+6.00$ \ci{-0.67}{+12.67} & 96\% \\
MathVision (free-form) & 15.79 & 20.18 & 20.18 & $+0.00$ \ci{-7.02}{+7.02} & $+4.39$ \ci{-2.63}{+12.28} & 94\% \\
\bottomrule
\end{tabular}
\end{table}

\begin{figure}[h]
\centering
\includegraphics[width=\textwidth]{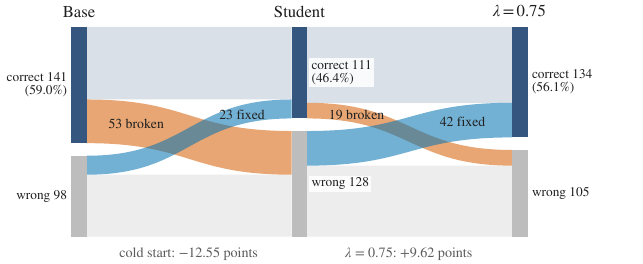}
\caption{Where the answers go on the 239 image-requiring MathVista items. Bars:
items each model answers correctly (dark) or wrongly (grey). Ribbons: items whose
answer changes from one model to the next. The cold start breaks 53 answers and
fixes 23 ($-12.55$ points); $\lambda = 0.75$ fixes 42 of the student's wrong
answers and breaks 19 ($+9.62$ points).}
\label{fig:answer_flow}
\end{figure}

\paragraph{Where the recovery lands, by benchmark.} Table~\ref{tab:lambda_strata}
applies blind-teacher stratification to four benchmarks. MathVista and MMStar
carry a resolvable cost, both on image-requiring items. On MathVista,
$\lambda = 0.75$ returns 9.62 of the 12.55 points lost there, a resolvable gain
(\S\ref{sec:lambda_tradeoff}); on MMStar its gain of 2.07 is not resolvable. On
LogicVista and WeMath the student's cost is not resolvable in either stratum, and
$\lambda = 0.75$ still improves on the student in one stratum each: by 10.34 on
image-requiring LogicVista items and by 10.87 on text-solvable WeMath items.
Figure~\ref{fig:answer_flow} follows the individual answers on the image-requiring
MathVista items. Against the base, $\lambda = 0.75$ leaves no resolvable cost on the image-requiring
items of MathVista ($-2.93$ \ci{-9.21}{+3.35}) or MMStar ($-4.98$ \ci{-11.20}{+0.83}).

\begin{table}[h]
\centering
\caption{Blind-teacher strata on four benchmarks: the student's cost against the
base, and the gain of $\lambda = 0.75$ over the student. $\star$: interval excludes
zero.}
\label{tab:lambda_strata}
\scriptsize
\setlength{\tabcolsep}{3pt}
\begin{tabular}{llccc}
\toprule
Benchmark & Stratum & Items & Student $-$ base & $\lambda = 0.75$ $-$ student \\
\midrule
MathVista & image-requiring & 239 & $-12.55$ \ci{-19.67}{-5.44}$^{\star}$ & $+9.62$ \ci{+2.93}{+15.90}$^{\star}$ \\
 & text-solvable & 61 & $+1.64$ \ci{-11.48}{+14.75} & $+4.92$ \ci{-6.56}{+16.39} \\
MMStar & image-requiring & 241 & $-7.05$ \ci{-12.03}{-2.07}$^{\star}$ & $+2.07$ \ci{-3.73}{+7.88} \\
 & text-solvable & 59 & $+11.86$ \ci{+0.00}{+23.73} & $+5.08$ \ci{-8.47}{+18.64} \\
LogicVista & image-requiring & 203 & $-6.90$ \ci{-15.27}{+0.99} & $+10.34$ \ci{+2.96}{+17.73}$^{\star}$ \\
 & text-solvable & 97 & $-8.25$ \ci{-19.59}{+4.12} & $+9.28$ \ci{-2.06}{+20.62} \\
WeMath & image-requiring & 208 & $+0.96$ \ci{-7.21}{+8.65} & $+3.85$ \ci{-3.37}{+11.06} \\
 & text-solvable & 92 & $-2.17$ \ci{-11.96}{+8.70} & $+10.87$ \ci{+2.17}{+19.57}$^{\star}$ \\
\bottomrule
\end{tabular}
\end{table}

\subsection{Choosing $\lambda$ on a Selection Set}
\label{app:mv600}

The selection rule is the one stated in \S\ref{sec:lambda_family}: among
$\lambda \in \{0.25, 0.50, 0.75\}$, take the largest whose accuracy is resolvably above
the student's and whose image-requiring accuracy is not resolvably below the base's.
We used a selection set and a test set. For the selection set, MathVista testmini 300--599, our first written note
recorded only the second condition, which every $\lambda$ passes there; the full rule,
applied afterwards, picks $\lambda = 0.50$, since $\lambda = 0.75$ is not above the student
on this set. We then wrote the full rule down before running questions 600--999,
which were used for no choice, and report all three $\lambda$ there. Only this last
step is prospective. All runs follow the protocol of
Table~\ref{tab:verdict}, with strata from the same blind teacher.
Table~\ref{tab:mv600} gives each set and all 1{,}000 questions. On 300--599 the
student's cost is small and $\lambda = 0.75$ is not above the student, so the rule
picks $\lambda = 0.50$. On 600--999, $\lambda = 0.50$ is 8.00 points above the student
and 2.75 above the base; $\lambda = 0.75$ is also resolvably above the student there
and not resolvably below the base. Over all 1{,}000 questions, $\lambda = 0.75$
recovers two-thirds of the student's cost and keeps 81\% of its median length.

\begin{table}[h]
\centering
\caption{MathVista testmini in three sets and in full: the 300 questions of the main
text, the 300 used to choose $\lambda$, and 400 used for no choice. Item-paired
differences with 95\% bootstrap intervals. Length kept: median length over the
student's. $\star$: interval excludes zero.}
\label{tab:mv600}
\scriptsize
\setlength{\tabcolsep}{2.5pt}
\begin{tabular}{lllll}
\toprule
& 0--299 (main text) & 300--599 (selection) & 600--999 (test) & All 1{,}000 \\
\midrule
Items (image-requiring) & 300 (239) & 300 (221) & 400 (299) & 1{,}000 (759) \\
Student $-$ base & $-9.67$ \ci{-15.67}{-3.67}$^{\star}$ & $-4.00$ \ci{-10.00}{+2.00} & $-5.25$ \ci{-10.75}{+0.00} & $-6.20$ \ci{-9.60}{-2.90}$^{\star}$ \\
\quad image-requiring & $-12.55$ \ci{-19.67}{-5.44}$^{\star}$ & $-3.62$ \ci{-11.31}{+3.62} & $-6.35$ \ci{-12.71}{-0.33}$^{\star}$ & $-7.51$ \ci{-11.33}{-3.56}$^{\star}$ \\
$\lambda = 0.50$ $-$ student & $+7.00$ \ci{+1.33}{+13.00}$^{\star}$ & $+5.67$ \ci{+0.33}{+11.33}$^{\star}$ & $+8.00$ \ci{+3.00}{+13.25}$^{\star}$ & $+7.00$ \ci{+3.90}{+10.10}$^{\star}$ \\
$\lambda = 0.50$ $-$ base, image-req. & $-3.35$ \ci{-9.21}{+2.51} & $+0.45$ \ci{-5.43}{+6.33} & $+1.67$ \ci{-3.68}{+6.69} & $-0.26$ \ci{-3.43}{+3.03} \\
$\lambda = 0.75$ $-$ student & $+8.67$ \ci{+3.00}{+14.33}$^{\star}$ & $-1.67$ \ci{-7.00}{+3.67} & $+5.00$ \ci{+0.50}{+9.50}$^{\star}$ & $+4.10$ \ci{+1.20}{+7.10}$^{\star}$ \\
$\lambda = 0.75$ $-$ base, image-req. & $-2.93$ \ci{-9.21}{+3.35} & $-6.33$ \ci{-13.57}{+1.36} & $+0.67$ \ci{-5.02}{+6.69} & $-2.50$ \ci{-6.19}{+1.19} \\
Length kept, $\lambda = 0.50$ / $0.75$ & 19\% / 83\% & 17\% / 77\% & 18\% / 84\% & 18\% / 81\% \\
\bottomrule
\end{tabular}
\end{table}

\subsection{Full Benchmarks}
\label{app:full}

The accuracy comparisons of the main text use the first 300 items of each benchmark.
To test whether the conclusions depend on these 300 items, we evaluate the base, the
student, and $\lambda = 0.75$ on every item of MMStar, LogicVista, and WeMath, under
the protocol of Table~\ref{tab:verdict}. All 1{,}000 MathVista testmini items are in
Table~\ref{tab:mv600}; MathVision testmini is already complete.

\begin{table}[h]
\centering
\caption{Full benchmarks. Length kept: median response length of $\lambda = 0.75$ as a
share of the student's. $\star$: interval excludes zero.}
\label{tab:full}
\scriptsize
\setlength{\tabcolsep}{3pt}
\begin{tabular}{lcccclllc}
\toprule
Benchmark & Items & Base & Student & $\lambda=0.75$ & Student $-$ base & $\lambda$ $-$ student & $\lambda$ $-$ base & Length kept \\
\midrule
MMStar & 1{,}500 & 51.40 & 52.13 & 54.00 & $+0.73$ \ci{-2.27}{+3.47} & $+1.87$ \ci{-0.80}{+4.40} & $+2.60$ \ci{-0.20}{+5.47} & 76\% \\
LogicVista & 448 & 39.73 & 35.94 & 44.42 & $-3.79$ \ci{-9.15}{+1.79} & $+8.48$ \ci{+3.12}{+13.62}$^{\star}$ & $+4.69$ \ci{-1.12}{+10.49} & 95\% \\
WeMath & 1{,}740 & 50.92 & 50.11 & 53.79 & $-0.80$ \ci{-3.45}{+1.90} & $+3.68$ \ci{+1.26}{+6.15}$^{\star}$ & $+2.87$ \ci{+0.11}{+5.63}$^{\star}$ & 96\% \\
\bottomrule
\end{tabular}
\end{table}

The conclusions hold on the full benchmarks. On three benchmarks and 3{,}688 items,
the gain from distillation is again not measurable. Our interpolation resolvably
recovers accuracy on LogicVista and WeMath, on WeMath it is also above the base
before distillation, and it keeps 95--96\% of the student's reasoning length. With
the item count raised to nearly six times, the effect of interpolation remains
resolvable, so it is not a chance result of the first 300 items.

\subsection{Three Levers, Three Costs}
\label{app:levers}

Table~\ref{tab:levers} applies each lever to the student and measures all three
parts of the cost. Each lever moves its own part resolvably. Off the diagonal, forcing also raises
image-requiring accuracy, because the answers it recovers include image-requiring
ones; the teacher change leaves 16 responses without an answer and moves the
perception cost by $-4.60$, which is not resolvable; and $\lambda = 0.75$ removes
1.21 of the 8.26 points of extra hallucination, which is resolvable but small.

\begin{table}[h]
\centering
\caption{Each lever against each part of the cost: the student after the lever minus
the student before it. No answer: MathVista responses with no extractable answer
(for forcing, against the unforced run; otherwise after forcing). Hallucination:
AMBER CHAIR, bootstrap over images. Perception: accuracy on the 239 image-requiring
MathVista items. $^a$The AMBER runs are not forced: the forcing cue asks for an answer, which
a description does not have; how many descriptions reach the budget is in Table~\ref{tab:config}. $^b$The answers forcing recovers include image-requiring ones, which is why the perception cost is measured with forcing on (Appendix~\ref{app:forcing}).
$\star$: interval excludes zero.}
\label{tab:levers}
\scriptsize
\setlength{\tabcolsep}{3pt}
\begin{tabular}{lcccc}
\toprule
Lever & Acts & No answer & Hallucination (CHAIR) & Perception (accuracy) \\
\midrule
Force a conclusion & inference & $36 \to 0$ & n/a$^a$ & $+10.46$ \ci{+4.18}{+16.74}$^{\star b}$ \\
Teacher R1-Distill-Llama-8B & training & $0 \to 16$ & $-8.62$ \ci{-9.68}{-7.56}$^{\star}$ & $-4.60$ \ci{-11.30}{+1.67} \\
Interpolation, $\lambda = 0.75$ & after training & $0 \to 0$ & $-1.21$ \ci{-2.14}{-0.26}$^{\star}$ & $+9.62$ \ci{+2.93}{+15.90}$^{\star}$ \\
\bottomrule
\end{tabular}
\end{table}

\subsection{Another Model Family: Gemma-3-4B}
\label{app:gemma}

\emph{Configuration.} The student is Gemma-3-4B-it; the teacher, the training traces,
and the recipe are those of Qwen: the same Qwen3-8B reasoning traces, learning rate
$5\times10^{-5}$, batch size 256, three epochs (609 steps, about eight hours on two
H200 GPUs), with only the language model trained and the vision tower frozen.
Interpolation, the evaluation protocol, forced conclusions, and symmetric extraction
are exactly as in the main text. Hallucination is CHAIR with exact matching on all
1{,}004 AMBER images.

\begin{table}[h]
\centering
\caption{Gemma-3-4B, accuracy and hallucination (questions 0--299; median words in
parentheses).}
\label{tab:gemma_full}
\scriptsize
\begin{tabular}{lcccc}
\toprule
& Base & Student & $\lambda = 0.75$ & $\lambda = 0.50$ \\
\midrule
MathVista & 46.00 (67) & 45.00 (1{,}095) & 46.00 (935) & 48.33 (863) \\
MMStar & 60.00 (89) & 55.33 (769) & 62.33 (538) & 56.33 (451) \\
LogicVista & 33.33 (101) & 35.33 (1{,}228) & 38.00 (1{,}138) & 44.00 (999) \\
WeMath & 59.00 (216) & 45.33 (1{,}200) & 51.67 (1{,}163) & 50.33 (1{,}083) \\
AMBER CHAIR $\downarrow$ & 19.50 (235) & 27.43 (407) & 24.76 (398) & 23.43 (398) \\
\bottomrule
\end{tabular}
\end{table}

\emph{Scored with VOLD's own pipeline, the conclusions also hold.} We also rescore
Gemma's responses with VLMEvalKit and the GPT-4o-mini judge (Table~\ref{tab:gemma_vold}).

\begin{table}[h]
\centering
\caption{Gemma-3-4B, scored with VOLD's pipeline. $\star$: interval excludes zero.}
\label{tab:gemma_vold}
\footnotesize
\begin{tabular}{lccc}
\toprule
& Student $-$ base & $\lambda = 0.75$ $-$ student & $\lambda = 0.50$ $-$ student \\
\midrule
MathVista & $-5.00$ & $+0.33$ & $+4.00$ \\
MMStar & $-7.67^{\star}$ & $+6.67^{\star}$ & $+1.33$ \\
LogicVista & $-5.00$ & $+7.33^{\star}$ & $+13.67^{\star}$ \\
WeMath & $-18.67^{\star}$ & $+5.67^{\star}$ & $+10.33^{\star}$ \\
\bottomrule
\end{tabular}
\end{table}

\emph{The conclusions hold across model families and scoring pipelines.} With the
language model, the vision encoder, and the image tiling changed, and then the scoring
changed, the three conclusions of this paper still hold: the gain from distillation is
not measurable, the cost is real, and interpolation brings the cost back. Interpolation
transfers with no adjustment: we did not reselect the coefficient on Gemma but reused
$\lambda = 0.75$ and $0.50$ from Qwen, and under VOLD's pipeline it resolvably recovers
accuracy on MMStar, LogicVista, and WeMath, by up to 13.67 points on LogicVista. The
cost found here is thus not specific to one model, and interpolation is not a trick
that works only on Qwen: it is a general, training-free remedy that applies directly
to other models.

\FloatBarrier
\section{Signal Audit}
\label{app:audit}
\label{app:figs}

\begin{figure}[h]
\centering
\begin{subfigure}{0.48\textwidth}
\includegraphics[width=\textwidth]{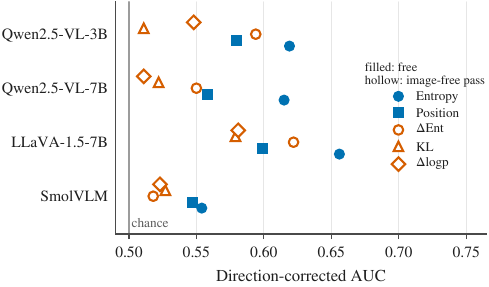}
\caption{Direction-corrected AUC of each signal alone.}
\end{subfigure}\hfill
\begin{subfigure}{0.48\textwidth}
\includegraphics[width=\textwidth]{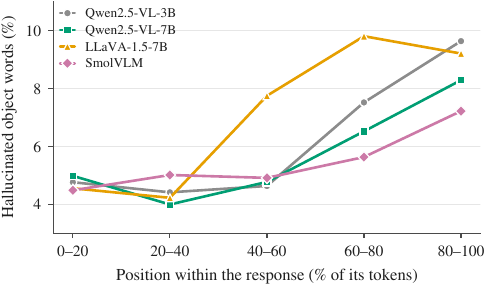}
\caption{Hallucination rate by position within the response.}
\end{subfigure}
\caption{Signal audit (Table~\ref{tab:detect}). Hallucinated object words
concentrate toward the end of a response, which is why position alone competes
with signals that need an extra forward pass.}
\label{fig:signal_audit}
\end{figure}

A line of work locates ungrounded tokens by comparing the next-token distribution
with and without the image~\citep{vcd2024,tlvs2025,vgs2025,vigtuq2025}, at the
price of a second, image-free forward pass, and \citet{rethinkingcd2026} find that
the end-task gains of contrastive decoding built on such signals are largely
spurious. We ran the same audit on four models (Table~\ref{tab:detect},
Figure~\ref{fig:signal_audit}). Two signals that cost nothing, token entropy and
relative position in the response, separate hallucinated from faithful object
words as well as the three image-contrast signals do, and adding the three to the
two changes AUC by $-0.001$ to $+0.020$. Four contrastive-decoding variants built
on these signals do not lower CHAIR (Table~\ref{tab:steer}).

AUCs are direction-corrected, $|\mathrm{AUC} - 0.5| + 0.5$, so that a signal that
is lower on hallucinated words also counts as discriminative. Combined AUCs come
from logistic regression under 5-fold cross-validation grouped by image, so the
tokens of one description never fall on both sides of a split.

\begin{table}[h]
\centering
\caption{Left: how well each signal alone separates hallucinated from faithful
object words. Right: the two free signals (entropy and relative position) alone,
and with the three image-contrast signals added. AMBER, all 1{,}004 images.}
\label{tab:detect}
\footnotesize
\begin{tabular}{lccccc@{\hskip 2em}ccc}
\toprule
& \multicolumn{5}{c}{Single signal} & \multicolumn{3}{c}{Combined} \\
\cmidrule(r){2-6}\cmidrule(l){7-9}
Model & Entropy & Position & $\Delta$Ent & KL & $\Delta$logp & Free & $+$Image & Gain \\
\midrule
Qwen2.5-VL-3B & 0.619 & 0.580 & 0.594 & 0.511 & 0.548 & 0.626 & 0.632 & $+0.005$ \\
Qwen2.5-VL-7B & 0.615 & 0.558 & 0.550 & 0.522 & 0.511 & 0.600 & 0.599 & $-0.001$ \\
LLaVA-1.5-7B & 0.656 & 0.599 & 0.622 & 0.579 & 0.581 & 0.674 & 0.683 & $+0.009$ \\
SmolVLM & 0.554 & 0.547 & 0.518 & 0.527 & 0.523 & 0.551 & 0.571 & $+0.020$ \\
\bottomrule
\end{tabular}
\end{table}

\begin{table}[h]
\centering
\caption{Four contrastive-decoding variants against no steering, Qwen2.5-VL-3B on
all 1{,}004 AMBER images, paired by image (CHAIR without steering: 14.51; all five variants, this unsteered reference
included, come from one separate generation run, so the reference differs from
the base's 15.38 in the main text). None
lowers CHAIR; the confidence-weighted variant raises it. $\star$: interval
excludes zero.}
\label{tab:steer}
\footnotesize
\begin{tabular}{lcc}
\toprule
Variant & $\Delta$CHAIR & 95\% CI \\
\midrule
constant & $+0.82$ & \ci{-0.19}{+1.80} \\
visual & $-0.49$ & \ci{-1.40}{+0.44} \\
confidence & $+1.14^{\star}$ & \ci{+0.08}{+2.19} \\
both & $+0.72$ & \ci{-0.20}{+1.59} \\
\bottomrule
\end{tabular}
\end{table}

\end{document}